\documentclass[lettersize,journal]{IEEEtran}
\usepackage{amsmath,amsfonts}
\usepackage{algorithmic}
\usepackage{array}
\usepackage[caption=false,font=normalsize,labelfont=sf,textfont=sf]{subfig}
\usepackage{textcomp}
\usepackage{stfloats}
\usepackage{url}
\usepackage{verbatim}
\usepackage{graphicx}
\usepackage{cite}
\usepackage{booktabs}
\usepackage{amsmath}
\usepackage{amssymb}
\usepackage{multirow}
\usepackage{adjustbox}
\usepackage{wrapfig} 
\usepackage{colortbl} 
\usepackage{enumitem}
\usepackage{kotex} 
\usepackage{CJKutf8} 

\newcommand{\etal}{\textit{et al.}}
\usepackage{xcolor} 
\definecolor{Highlight}{HTML}{39b54a}  
\definecolor{Cerulean}{HTML}{00A2E3}  
\newcommand{\hl}[1]{\textcolor{Highlight}{#1}}

\newcommand{\PARt}[1]{\vskip4pt \noindent {\bf #1}} 
\newcommand{\PAR}[1]{\vskip4pt \noindent {\bf #1.~}} 

\usepackage[ruled, vlined, linesnumbered]{algorithm2e} 

\SetKwComment{PythonStyleComment}{\# }{}

\SetCommentSty{mycommfont}

\usepackage{devanagari} 

\begin{document}

\title{Character Box and Segment Combination: \\ Simple and Effective Synthetic Data for Low-Resource Text Recognition}



\author{Jeonghun Baek,~\IEEEmembership{Member,~IEEE,}
        Eunchung Noh,
        Yusuke Matsui,~\IEEEmembership{Member,~IEEE,}
        Kiyoharu Aizawa,~\IEEEmembership{Fellow,~IEEE,}
        \thanks{Jeonghun Baek, Yusuke Matsui, and Kiyoharu Aizawa are with The University of Tokyo, Tokyo, 113–8656, Japan.}%
        \thanks{Eunchung Noh is with Samsung Electronics, Suwon, 16677, South Korea.}%
}

\markboth{Journal of \LaTeX\ Class Files,~Vol.~14, No.~8, August~2021}%
{Shell \MakeLowercase{\textit{et al.}}: A Sample Article Using IEEEtran.cls for IEEE Journals}

\IEEEpubid{0000--0000/00\$00.00~\copyright~2021 IEEE}

\maketitle

\begin{abstract} 
Character box combination (CBC) generates pseudo-word images by merging individual character images, providing a simple and efficient way to create synthetic data. While previous studies have confirmed the effectiveness of CBC, it has mainly been validated on text with simple backgrounds. However, in real-world scenarios, text data often has complex backgrounds. This is especially common in low-resource text datasets. Applying CBC to text with complex backgrounds frequently produces images that appear unnatural. This occurs because each character image has its own background, while typical word images have a uniform background at the word level. To address this issue, we propose a method called character segment combination (CSC). Using the segment anything model (SAM), we isolate the character segment from each character image, then combine these segments on a unified word-level background. The combined image by CSC looks more natural than that by CBC. While CSC doesn’t always outperform CBC, the union of CBC and CSC, which we call character box and segment combination (CBSC), performs significantly better than CBC alone. Furthermore, while the existing synthetic text generator uses over fifteen types of augmentations, our method uses only three. Using four low-resource text datasets, we demonstrate that our method can quickly generate effective synthetic data.
\end{abstract}


\section{Introduction}\label{sec:intro}
Most text recognition studies have focused on English, primarily utilizing large datasets.
In contrast, only a few studies have addressed what we refer to as low-resource datasets, which contain relatively small amounts of data. 
Recognizing text in these low-resource datasets remains a challenge.
Moreover, most existing research is model-centric, with limited efforts to fully leverage the available data in low-resource settings. 

This paper introduces character combination methods to fully utilize low-resource data.
Since a word consists of individual characters, word images can be generated by combining character images (referred to here as `character boxes').
By merging various character boxes, we can create diverse word images, which allows for better utilization of a limited amount of real data.
We refer to this method as character box combination (CBC). 
Previous studies have demonstrated CBC using the Chinese handwritten dataset CASIA-HWDB~\cite{CASIA-HWDB}, which resulted in significant performance improvements~\cite{shen2016method,wu2017handwritten,peng2019fast,zhu2020attention,xie2020high,liu2021searching,peng2022recognition}.

\begin{figure}[t]
    \centering
    \subfloat[CBC on text with simple backgrounds]{\includegraphics[width=0.98\linewidth]{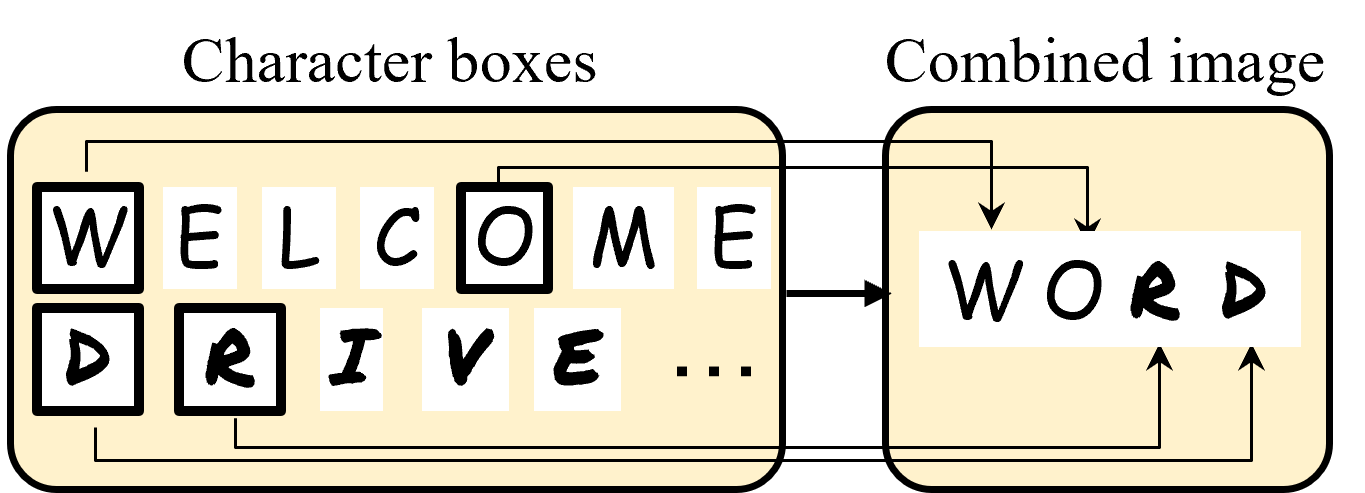}
    \label{fig:CBC-simple}}
    \quad\quad
    \subfloat[CBC on text with complex backgrounds]{\includegraphics[width=0.98\linewidth]{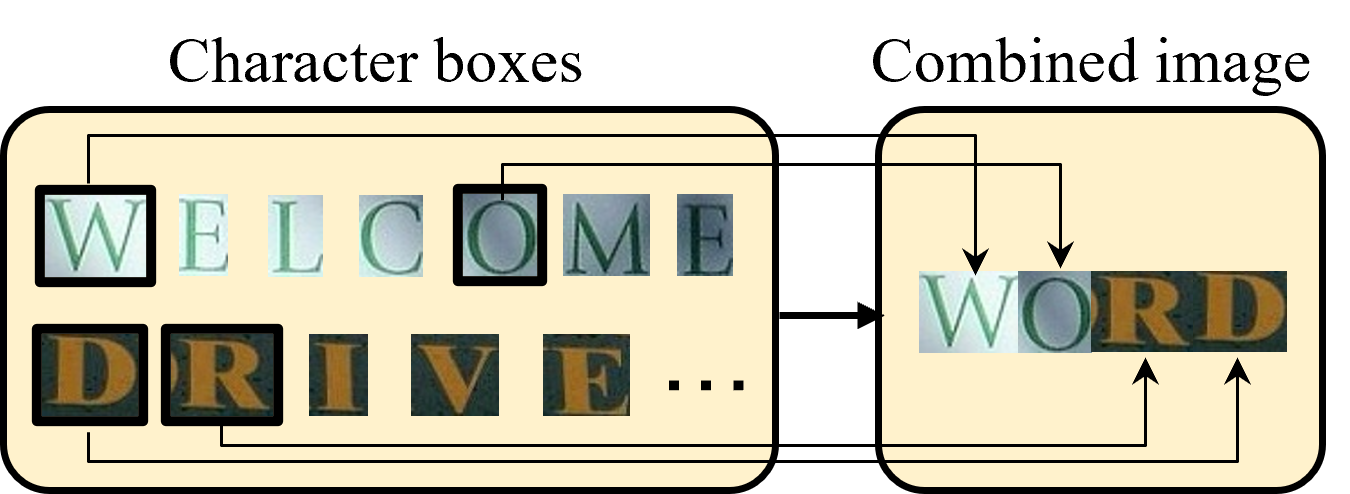}
        \label{fig:CBC-complex}}
    \caption{
    CBC applied to text with (a) simple backgrounds and (b) complex backgrounds. 
    Applying CBC to text with complex backgrounds results in an unnatural image with multiple character-level backgrounds.
    }
    \label{fig:CBC}
\end{figure} 

However, CBC can sometimes result in unnatural images. When applied to text with simple backgrounds (typically white), CBC produces natural images, as shown in Figure~\ref{fig:CBC-simple}.
In contrast, when applied to text with complex backgrounds—featuring various colors, gradients, textures, shadows, and more—CBC tends to create unnatural images, as illustrated in Figure~\ref{fig:CBC-complex}.
This occurs because the combined image, created from multiple character boxes, contains multiple character-level backgrounds. Since typical word images have a single, unified background, these combined images appear noticeably unnatural.
\IEEEpubidadjcol

\begin{figure*}[t]
\centering
    \includegraphics[width=\linewidth]{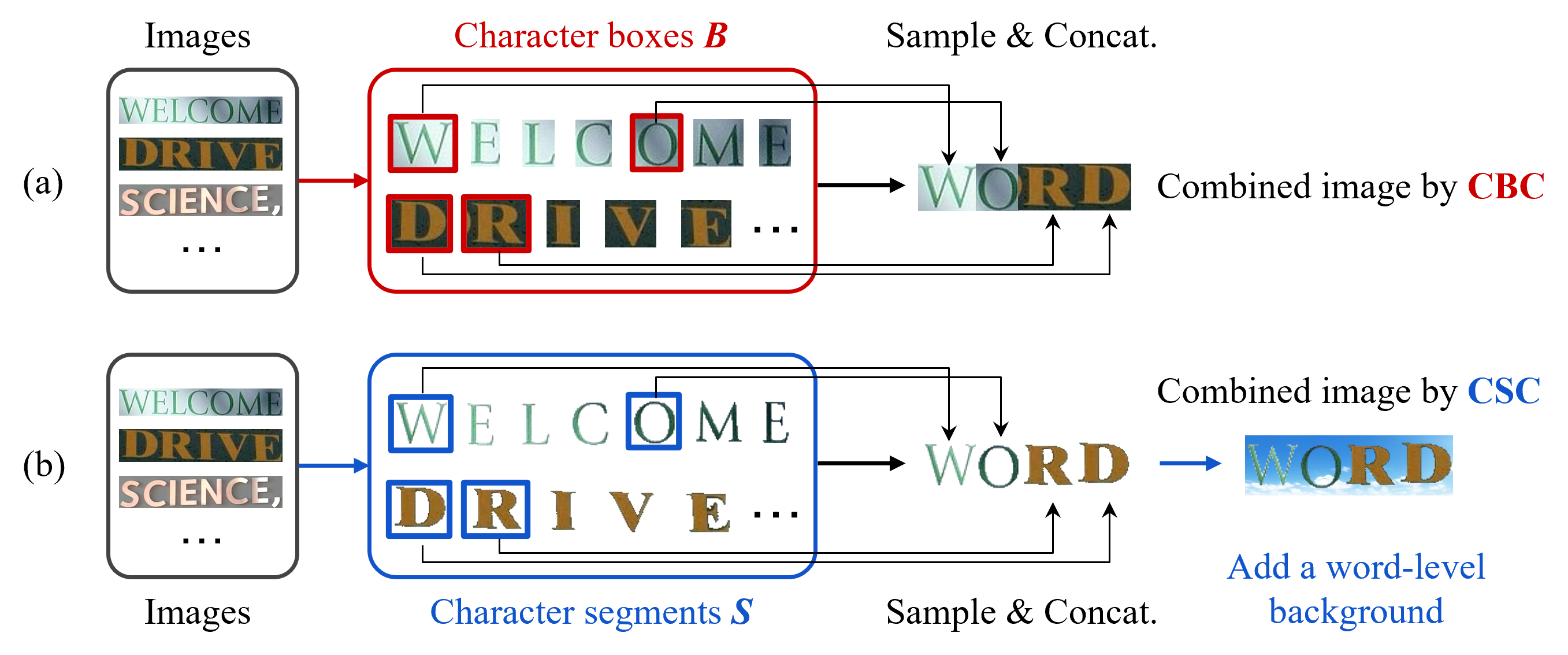}
    \vspace{-6mm}
    \caption{
    Overview of (a) character box combination (CBC) and (b) our proposed character segment combination (CSC). 
    The combined image generated by CSC appears more realistic than that generated by CBC, as CSC reduces character-level background regions.
    Furthermore, unlike existing synthetic text generators such as MJSynth~\cite{MJSynth}, SynthText~\cite{SynthText}, and SynthTIGER~\cite{TIGER}, which use many augmentations, CBC and CSC rely on only three augmentations, making them significantly simpler.
    }
  \label{fig:overview}
\end{figure*}

To address this issue, we propose a method called character segment combination (CSC), which reduces the character-level background regions in the combined image. 
CSC merges character segments instead of boxes, with each segment containing significantly less background than a character box. 
As a result, the combined image generated by CSC appears more realistic than that generated by CBC, as shown in Fig.~\ref{fig:overview}.

When comparing the performance of CBC and CSC, CSC did not always outperform CBC, as its effectiveness depends on segmentation quality. 
However, we find that the union of CBC and CSC, referred to as character box and segment combination (CBSC), consistently outperforms CBC alone.
Furthermore, the union of real data and CBSC significantly improves performance compared to using real data alone.
We also compare our methods with the existing synthetic text generator SynthTIGER~\cite{TIGER}. 
The union of CBSC and SynthTIGER performs better than SynthTIGER alone, indicating that CBSC is highly compatible with existing synthetic data. 

In addition, we simplify the types of augmentations used to generate synthetic data (combined images). 
As a result, we can generate synthetic data more efficiently and quickly than existing methods. 
Surprisingly, our simplified approach outperforms methods that apply numerous augmentations. 
We demonstrate the effectiveness of CBSC on four low-resource text datasets containing text with complex backgrounds: M5HisDoc~\cite{M5HisDoc}, Kuzushiji~\cite{Kuzushiji}, ReCTS~\cite{ReCTS}, and MLT19~\cite{MLT19}.
In summary, our main contributions are as follows:
\begin{itemize}[leftmargin=*, noitemsep]
\item We propose character segment combination (CSC), which reduces character-level background regions in the combined image, resulting in images that look more realistic than those produced by CBC. 
The union of CBC and CSC, referred to as character box and segment combination (CBSC), consistently outperforms CBC alone.

\item We simplify the augmentation types used for CBC and CSC, enabling quicker generation of more effective combined images compared to methods that use numerous augmentations.

\item For future research, we will release the datasets generated by CBC and CSC, along with the code and character-level annotations for MLT19. 
Note that the official MLT19 dataset does not include character-level annotations; we manually annotated part of MLT19 to demonstrate CBC and CSC.
\end{itemize}

\begin{figure*}[t]
\centering
    \includegraphics[width=\linewidth]{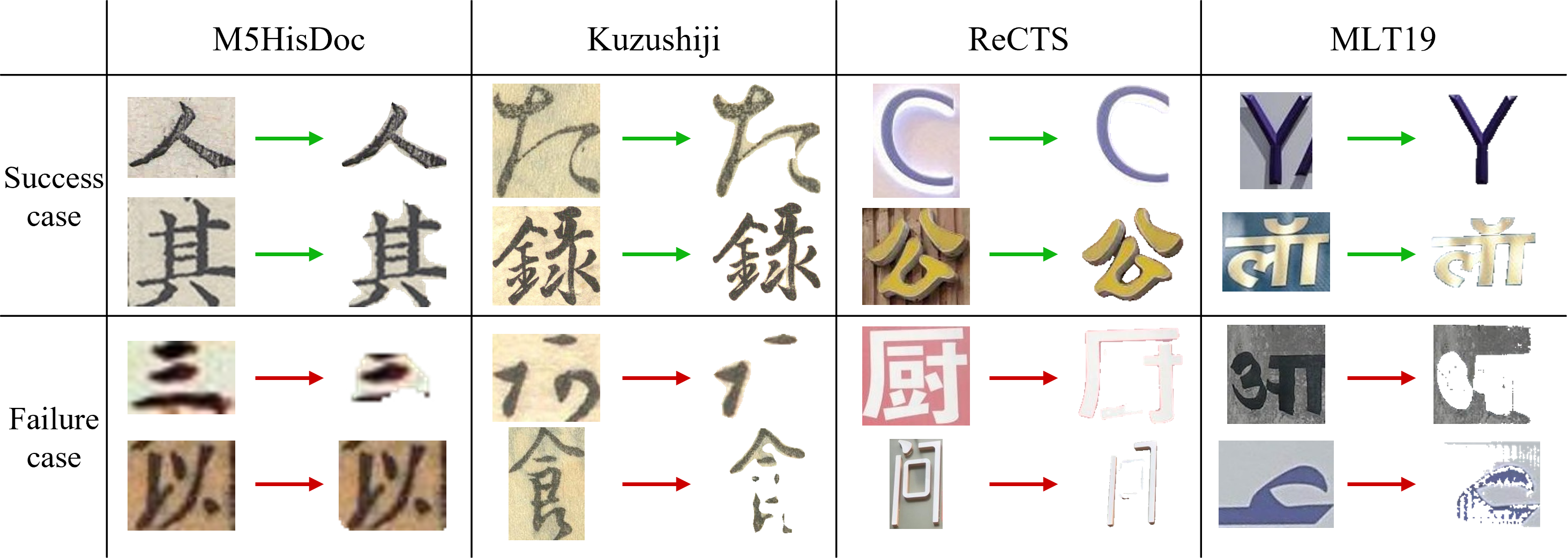}
    \vspace{-6mm}
    \caption{
    Success and failure cases of segmented characters by SAM~\cite{SAM}. 
    The left side of the arrow shows SAM’s box prompt area, and the right side shows the segmented character.
    }
  \label{fig:segment}
\end{figure*}

\section{Related Work} 
In this section, we briefly review methods for text recognition, low-resource text datasets, and character box combination (CBC).

\PAR{Text Recognition Methods}
The text recognition task is roughly divided into two subtasks: handwritten text recognition (HTR) and scene text recognition (STR).
The two subtasks share similar model architectures, with STR models frequently applied to HTR tasks, as demonstrated by models such as SeqCLR~\cite{aberdam2021seqclr}, DIG~\cite{DiG}, and TrOCR~\cite{li2023trocr}.
This study also uses STR models to perform both HTR and STR tasks.
STR models have evolved alongside advancements in feature extractors, which are essential for distinguishing text from complex backgrounds typically found in scene images.
The most traditional STR model is CRNN~\cite{CRNN}. 
CRNN uses VGG~\cite{VGG}-based feature extractor and is well-known for its lightweight design. 
After CRNN, models like FAN~\cite{FAN}, ASTER~\cite{ASTER}, MORAN~\cite{moran}, and TRBA~\cite{TRBA} adopted ResNet~\cite{ResNet} as the feature extractor and improved performance.
With the rise of the Transformer~\cite{Transformer}, many STR models, such as SATRN~\cite{satrn}, MASTER~\cite{Lu2021MASTER}, and ABINet~\cite{ABINet}, have incorporated the Transformer architecture.
More recently, models like SVTR~\cite{SVTR}, PARSeq~\cite{PARSeq}, SIGA~\cite{guan2023SIGA}, and CCD~\cite{Guan_2023_ICCV_CCD} adopted ViT~\cite{ViT}-based architecture, continuing to push the performance boundaries.

\PAR{Low-Resource Text Datasets} 
Text recognition methods have primarily been studied using large amounts of English data. 
Datasets like TextOCR~\cite{TextOCR}, IntelOCR~\cite{IntelOCR}, and HierText~\cite{HierText} contain approximately one to two million word images. 
Two well-known synthetic datasets, MJSynth~\cite{MJSynth} and SynthText~\cite{SynthText}, include 9M and 7M word images, respectively.
In contrast, many other datasets are significantly smaller than these large English datasets, often containing only hundreds to tens of thousands of samples. 
In this paper, we refer to these as low-resource text datasets.
Various types of low-resource datasets are periodically released, such as ancient handwritten text datasets like M5HisDoc~\cite{M5HisDoc} and Kuzushiji~\cite{Kuzushiji}, multilingual scene text datasets like ReCTS~\cite{ReCTS} and MLT19~\cite{MLT19}, as well as specialized datasets such as seal text~\cite{yu2023icdarSeal} and ciphered text~\cite{megyesi2020decryptionCipher,HIP2023Ciphered}.
These datasets continue to present significant challenges.

\PAR{Character Box Combination (CBC)}
The effectiveness of CBC has been demonstrated primarily in recognizing handwritten text with simple (usually white) backgrounds. 
Most studies have used the Chinese handwritten dataset CASIA-HWDB~\cite{CASIA-HWDB}. 
CBC is typically created by placing isolated character images on a white background~\cite{shen2016method,wu2017handwritten,peng2019fast,zhu2020attention,xie2020high,peng2022recognition} or by replacing characters in the original image~\cite{liu2021searching}.

In addition to CASIA-HWDB, some studies have applied CBC to other datasets with simple (white) backgrounds. 
For instance, Ly~\etal~\cite{ly2018training} created CBC using the Japanese handwritten dataset Kondate~\cite{kondate} for Japanese HTR. 
Similarly, Souibgui~\etal~\cite{WACV2022Low} applied CBC to the Borg cipher text and the English IAM dataset~\cite{marti2002iam}. 
As a preprocessing step, Souibgui~\etal~performed binarization, converting the text images into black text on a white background.
In contrast to previous work, which primarily applied CBC to handwritten text with simple backgrounds, we apply both CBC and CSC to text with more complex backgrounds, such as scene text.

\section{Character Box and Segment Combination}\label{sec:CBSC}
We begin by introducing the concepts of two character combination methods: character box combination (CBC) and our proposed character segment combination (CSC).
We refer to the combination of CBC and CSC as character box and segment combination (CBSC).
Fig.~\ref{fig:overview} illustrates an overview of CBC and CSC. 
Afterward, we provide the detailed procedures for CBC and CSC in Algorithm~\ref{alg:CBC_CSC}.
Lastly, we compare the augmentation types used in previous methods with those in our approach.

\subsection{Character Box Combination (CBC)}\label{subsec:CBC}
CBC generates pseudo-word images by combining character box images, as shown in Fig.~\ref{fig:overview}a.
CBC requires the following materials: Word- or line-level images, character-level annotations, and word labels (vocabulary).
The images are denoted as $\mathcal{I}=\{I_1, I_2, \dots\}$, where $I_i$ is a single image.
A character-level annotation for $I_i$ is denoted by $A_i$, which is a set of tuples. 
Each tuple consists of a character label $c_i$ and a bounding box $\mathbf{b}_i\in\mathbb{N}^4$, i.e., $A_i = \{(c_1, \mathbf{b}_1), (c_2, \mathbf{b}_2), \dots \}$.
Here, $\mathbf{b}_i$ denotes the coordinates of the top-left corner along with the width and height to specify an area of $I_i$. 
For example, $A_1 = \{($``W''$, [0, 0, 30, 20]), ($``E''$, [30, 0, 15, 20]), \dots \}$. 
We define the set of all annotations as $\mathcal{A} = \{A_1, A_2, \dots\}$.
The word labels are denoted as $\mathcal{W}=\{\mathbf{w}_1, \mathbf{w}_2, \dots\}$, where $\mathbf{w}_i$ is a single word.
The word labels are target words to be combined.
For example, $\mathbf{w}_1 = $ ``WORD''. 

To create CBC, character boxes $\mathcal{B}$ are collected from images $\mathcal{I}$ using character-level annotations $\mathcal{A}$. 
Then, a combined image for a word $\mathbf{w}$ from $\mathcal{W}$ is created by following steps:
\begin{enumerate}[leftmargin=*, noitemsep]
    \item Sample character boxes $\mathbf{b}$s from $\mathcal{B}$ to form the word $\mathbf{w}$. For example, sample four character boxes ``W'', ``O'', ``R'', and ``D'' to form the word ``WORD''.

    \item Resize each character box to the same height.

    \item Concatenate the character boxes in sequence.
\end{enumerate}

\begin{figure}[t]
    \centering
    \includegraphics[width=\linewidth]{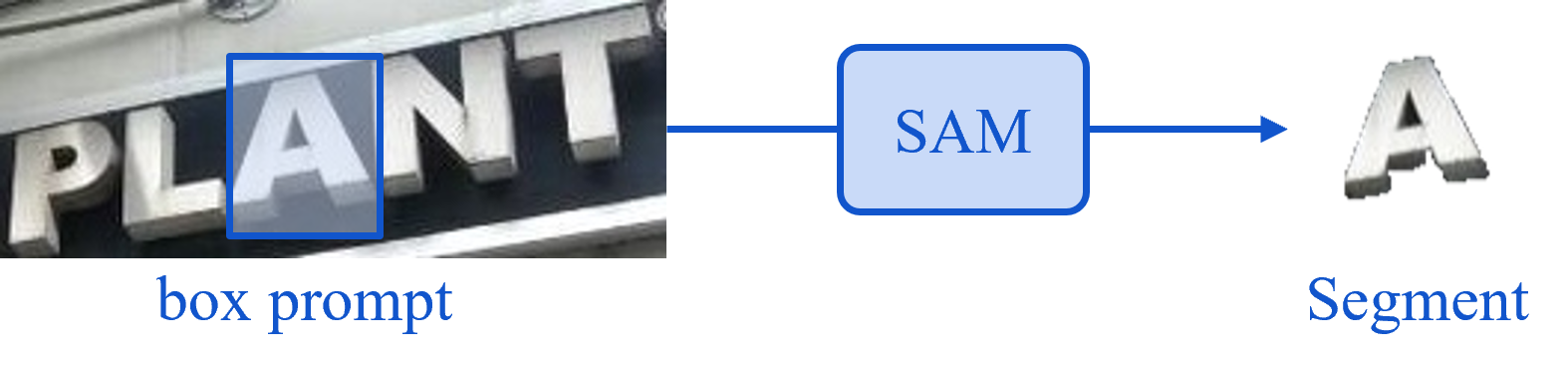}
    \vspace{-8mm}
    \caption{
    SAM with box prompts to segment individual characters in the image.
    }
  \label{fig:SAM}
\end{figure}

\subsection{Character Segment Combination (CSC)}\label{sec:CSC}
CSC generates pseudo-word images by combining character segments, as shown in Fig.~\ref{fig:overview}b.
The motivation behind CSC is to reduce the character-level background, which refers to the background region in each character box $\mathbf{b}$. 
Ideally, if character regions can be segmented perfectly, the background region in each character box $\mathbf{b}$ can be removed. 
As a result, the combined image, consisting of character segments placed on a single word-level background, becomes much closer to real data.

We use the foundation model for image segmentation called segment anything model (SAM)~\cite{SAM} to segment character regions.
SAM takes a real image along with a box prompt and outputs the corresponding character segment within the provided box. 
Fig.~\ref{fig:SAM} illustrates how SAM is used to segment character regions.

Although it is nearly impossible to perfectly segment character regions with current technology, SAM enables us to obtain high-quality character segments.
Fig.~\ref{fig:segment} shows the success and failure cases of segmented characters $\mathcal{S}$.

Occasionally, SAM produces incorrect segments, such as cutting off part of a character or segmenting the background instead of the character, as shown in Fig.~\ref{fig:segment}. 
In our study, we use these segments as-is, even if they contain errors. 
Despite these incorrect segments, the combined images generated by CSC remain effective.

The procedure of CSC is similar to CBC, with only 2 differences.
First, CSC uses character segments $\mathcal{S}$ instead of character boxes $\mathcal{B}$. 
Second, CSC adds a word-level background by sampling a background texture. 
This sampling step is the same as the one used in the well-known synthetic text generator SynthTIGER (STIGER)~\cite{TIGER}.

\subsection{Detailed Procedures for CBC and CSC}\label{sec:pseudocode}
We present the detailed procedures for CBC and CSC in Algorithm~\ref{alg:CBC_CSC}, using pseudocode.
CBC and CSC are created in two main steps. 
First, a dictionary containing character boxes or segments is built. 
Then, the character boxes or segments are retrieved from the dictionary to generate the combined images.

\begin{algorithm}[t]
\DontPrintSemicolon
\KwIn{$\mathcal{I} = \{I_1, I_2, \dots \}$, $\mathcal{A} = \{A_1, A_2, \dots \}$, $\mathcal{W}$}
\KwOut{$\mathcal{I}_\mathrm{cmb}$}
\PythonStyleComment{1. Collect character boxes $\mathcal{B}$ or segments $\mathcal{S}$ into a dictionary $D$}
$D \gets \mathrm{Empty~Dictionary}$ ~~\PythonStyleComment{Key: character label $c$, Value: image patch $p$}  
\For{$i \gets 1, 2, \dots $}{
    \For {$(\mathbf{b}, c) \in A_i$} {        
        \If{$\mathrm{CBC}$}{
        \PythonStyleComment{$p$ is character box $\mathbf{b}$}
        $p \gets$ \textsc{Crop}($I_i$, $\mathbf{b}$)}
        \ElseIf{$\mathrm{CSC}$}{
        \PythonStyleComment{$p$ is character segment $\mathbf{s}$}
        $p \gets$ \textsc{SAM}($I_i$, $\mathbf{b}$)}
        $D[c]$.\textsc{Append}($p$)
    }
}
\PythonStyleComment{2. Make combined images using the dictionary $D$}
$\mathcal{I}_\mathrm{cmb} \gets \emptyset$ ~~\PythonStyleComment{A set of combined images by CBC or CSC}   
\For{$\mathbf{w} \in \mathcal{W}$}{
    \PythonStyleComment{Combine character boxes or segments into $I_\mathrm{cmb}$}
    $I_\mathrm{cmb} \gets \mathrm{Empty~Image}$   \; 
    \For{$c \in \mathbf{w}$}{
        $p \gets $ Randomly select a patch from $D[c]$ \;
        \textsc{Concat}($I_\mathrm{cmb}$, \textsc{Resize}($p$)) 
    }
    \If{$\mathrm{CSC}$}{$I_\mathrm{cmb} \gets \textsc{AddBackground}(I_\mathrm{cmb})$}
    $\mathcal{I}_\mathrm{cmb} \gets \mathcal{I}_\mathrm{cmb} \cup \{I_\mathrm{cmb}\}$ \;
}
\Return{$\mathcal{I}_\mathrm{cmb}$}
\caption{Pseudocode for CBC and CSC}
\label{alg:CBC_CSC}
\end{algorithm}

\begin{table}[t]
    \tabcolsep=0.13cm
    \caption{Augmentation types for STIGER~\cite{TIGER} and our simplified CBC and CSC methods. 
    Our methods use significantly fewer augmentations, with only 3 augmentations.
    }
    \centering
    \vspace{-4mm}
    \label{tab:comp-type-aug}
        \begin{tabular}[t]{@{}l|l|l@{}}
            \toprule
             & \multicolumn{1}{c|}{STIGER~\cite{TIGER} (Over 15) } & \multicolumn{1}{c}{Ours (Only 3)} \\
            \midrule
            Aug. & font type, font size, font distortion, & character boxes, \\
            type & margin for each character, text shape, & height of char. image, \\
            &  text border, text shadow, text extrusion,  & background texture \\ 
            & text color, text texture, margin of text, \\
            & type of text transformation, midground text, \\ 
            & background color, background texture, \\ 
            & type of image blending, noise, ... \\
            \bottomrule
        \end{tabular}
\end{table}

\subsection{Comparison of Augmentation Types for STIGER and Our Method.}
Previous works~\cite{ly2018training,WACV2022Low} applied various augmentations to character images before combining them, such as adding margins, rotation, elastic distortion, and more. 
We simplify the augmentation types for CBC and CSC as much as possible. 
Table~\ref{tab:comp-type-aug} compares the augmentation types used in STIGER~\cite{TIGER} and our method. 
STIGER generates text using fonts and applies more than 15 types of augmentations. 
In contrast, our CBC and CSC methods are much simpler, using only 3 augmentations.

\section{Low-Resource Text Datasets}\label{sec:data}
In this section, we briefly introduce four datasets used in our experiments: M5HisDoc~\cite{M5HisDoc}, Kuzushiji~\cite{Kuzushiji}, ReCTS~\cite{ReCTS}, and MLT19~\cite{MLT19}. 
M5HisDoc and Kuzushiji are historical document datasets in Chinese and Japanese, respectively, and contain texts with complex backgrounds. 
For example, paper fading often results in color gradients, and in some cases, text from the next page is visible through the thin paper, adding to the background complexity.
ReCTS consists of texts found on signboards, with the content written in either English or Chinese. 
MLT19 is a representative multi-lingual text (MLT) dataset, containing texts in 10 languages: Arabic, Bengali, Chinese, English, French, German, Hindi, Italian, Japanese, and Korean.

Table~\ref{tab:statistic} provides the statistics for each dataset. 
We selected these datasets because they are challenging and include character-level annotations. 
Note that MLT19 does not have character-level annotations. 
To demonstrate CBC and CSC, we manually annotated around 2K word images per language from a subset of MLT19.
More details, including the preprocessing steps for each dataset, are provided in the supplementary materials.

\begin{table}[t] 
    \tabcolsep=0.2cm  
    \caption{
    Dataset statistics. The vocabulary, characters, and character types are counted within the training set.
    }
    \centering
    \label{tab:statistic}
    \vspace{-2mm}
    \begin{tabular}{@{}l|r|r|r|r@{}}
        \toprule
        Count type & M5HisDoc & Kuzushiji & ReCTS & MLT19 \\
        \midrule
        Train & 94K & 39K & 99K & 33K \\
        Test  & 46K & 20K & 10K & 5,993 \\
        Vocabulary & 82K & 34K & 51K & 13K \\
        Character & 1.1M & 695K & 440K & 107K \\
        Character types & 13K & 4,219 & 4,133 & 3,549 \\
        \bottomrule
    \end{tabular}
\end{table}

\begin{figure*}[t] 
    \centering
    \includegraphics[width=\linewidth]{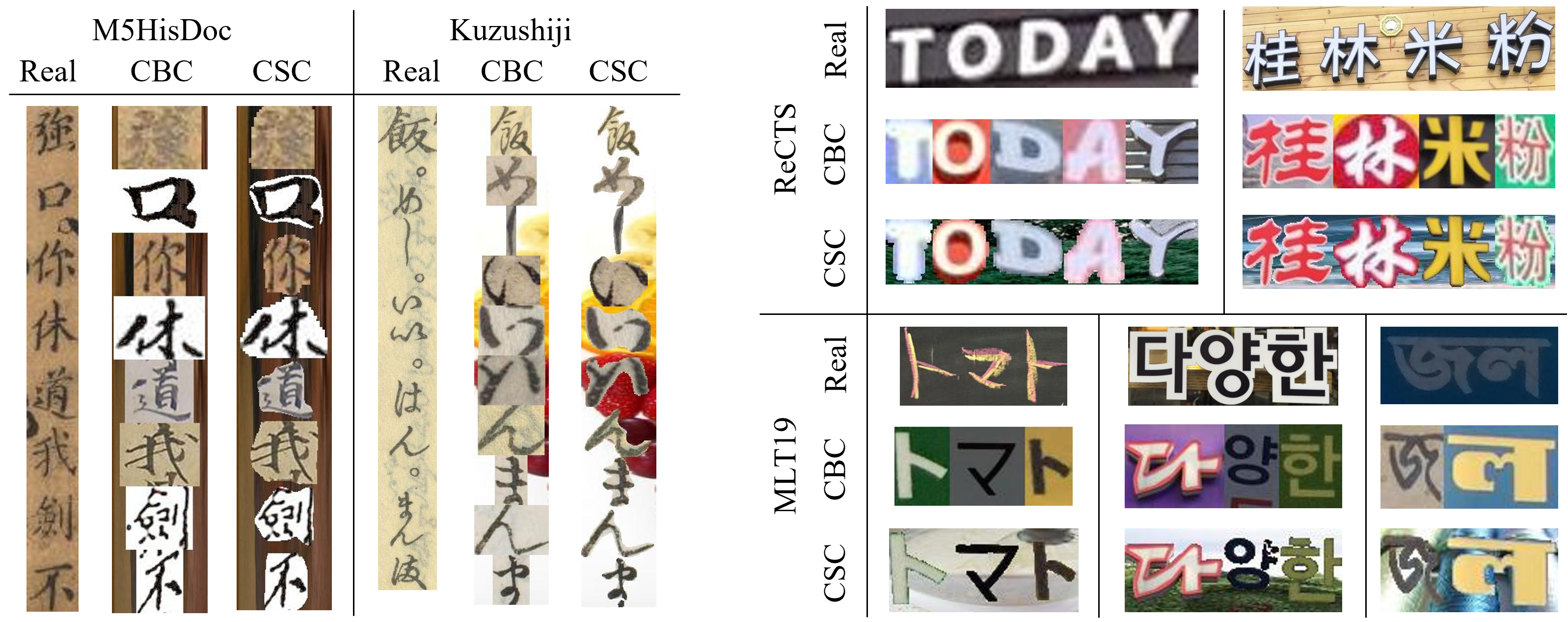}
    \vspace{-6mm}
    \caption{Examples of four datasets and the combined images by CBC or CSC: M5HisDoc~\cite{M5HisDoc}, Kuzushiji~\cite{Kuzushiji}, ReCTS~\cite{ReCTS}, and MLT19~\cite{MLT19}. 
    More examples are in the supplementary materials.
    }
    \label{fig:data}
\end{figure*}

\section{Experiments}\label{sec:experiment} 
In this section, we describe the experimental settings and present the results for four datasets: M5HisDoc~\cite{M5HisDoc}, Kuzushiji~\cite{Kuzushiji}, ReCTS~\cite{ReCTS}, and MLT19~\cite{MLT19}. 
Through various experiments, we demonstrate the effectiveness of CBC, CSC, and their combination, CBSC.

\subsection{Implementation Detail}\label{subsec:imple}
\PAR{Text Recognition Methods} 
We use three baseline models. 
Following previous works using MLT19~\cite{MRN,baek2023CLLSTR}, we adopt two baseline models: the traditional VGG-based model CRNN~\cite{CRNN} and the ViT-based model SVTR~\cite{SVTR}.
Additionally, we use the recently proposed FocalNet~\cite{focalnet}-based model LISTER~\cite{LISTER}. 
Most hyperparameters are kept the same as in the original papers. 
We use the AdamW~\cite{adamw} optimizer and the one-cycle learning rate scheduler~\cite{super-convergence}. 
Other hyperparameters used during training will be released with the code.
We use a single NVIDIA A100 GPU to train each model—CRNN, SVTR, or LISTER.
Both M5HisDoc and Kuzushiji datasets consist of vertical texts. 
To accommodate this, we rotated the texts 90 degrees counterclockwise before feeding them into the models.

\PAR{Evaluation Metric}
Following the ICDAR2019 competitions~\cite{ArT,ReCTS,LSVT,MLT19} and previous multilingual STR works~\cite{MRN,baek2023CLLSTR}, we use the normalized edit distance (NED, also called 1-NED) for evaluation.
NED normalizes the edit distance to a range between 0 and 1, where higher values indicate better performance.
NED is calculated as follows:
\begin{align}
\mathrm{NED} &= 1 - \sum^{N}_{i=1}\frac{\mathrm{ED}(\mathrm{GT}_i, \mathrm{Pred}_i)}{\mathrm{MaxLen}(\mathrm{GT}_i, \mathrm{Pred}_i)} 
\end{align}
where $\mathrm{GT}_i$ and $\mathrm{Pred}_i$ denote $i$-th ground truth and the model's prediction, respectively.
$\mathrm{ED()}$ returns the edit distance between two strings. 
$\mathrm{MaxLen()}$ returns the maximum length of the two strings. 
$N$ represents the total number of text instances (words or lines). 
The NED (\%) of each test set is used for evaluation.

In common practice for English text recognition, uppercase letters are converted to lowercase before evaluation, which is referred to as case-insensitive evaluation~\cite{TRBA,ASTER}.
However, unlike this practice, we do not convert uppercase to lowercase and instead use case-sensitive evaluation. 
Since the visual appearances of uppercase and lowercase letters differ, case-sensitive evaluation may more closely align with human evaluation.
Similarly, in ICDAR Chinese text recognition competitions (ArT~\cite{ArT} and LSVT~\cite{LSVT}), traditional and simplified Chinese characters are treated as the same label during evaluation. 
In contrast, we do not treat traditional and simplified Chinese characters as the same label.

\subsection{Generating Synthetic Data}
For each dataset, we create 300K combined images (except for MLT19) using CBC and CSC. 
Fig.~\ref{fig:data} shows examples of the four datasets and the combined images created by CBC or CSC.

The 300K word labels for the combined images are produced by repeating the sequence of words from the ground truth of the real data. 
Rather than randomly sampling words, we generate combined images by sequentially selecting words from the word labels. 
This ensures that the combined images have consistent labels without the influence of randomness.
For fair comparisons among CBC, CSC, and CBSC, we use an equal number of samples—300K for each. 
CBSC is the union of CBC and CSC, with 300K CBSC consisting of 150K CBC samples and 150K CSC samples.

\PAR{Details of CSC}
We use the pre-trained ``ViT-H SAM'' model to segment character regions in the image.
When adding a word-level background to the combined character images (hereafter referred to as the foreground), we first sample a background texture and resize it to match the foreground image size. 
This step follows the same process as STIGER~\cite{TIGER}, as described in \S\ref{sec:CSC}. 
Next, we calculate the overlap between the background and foreground and remove the overlapping region from the background.
Finally, the foreground is simply added to the background image. 
For background textures, we use the same 8,000 background images as existing synthetic text generators~\cite{SynthText,SynthMLT}.

\PAR{For M5HisDoc and Kuzushiji Datasets}
M5HisDoc and Kuzushiji consist of vertical texts. 
To account for this, when using CBC and CSC, we concatenate the characters vertically. 
For CBC, when generating vertical text, we add a word-level background after concatenating the character boxes, following the same approach used in CSC.

\PAR{For MLT19 Dataset}
In our experiments, we compare our method with the well-known synthetic multi-lingual text data SMLT~\cite{SynthMLT}. 
For fair comparisons, we use the 381K ground truth labels from SMLT and generate combined images with labels that exactly match those of SMLT.

\begin{figure}[t]
    \centering
    \subfloat[]
    {\includegraphics[width=0.46\linewidth, height=3cm]{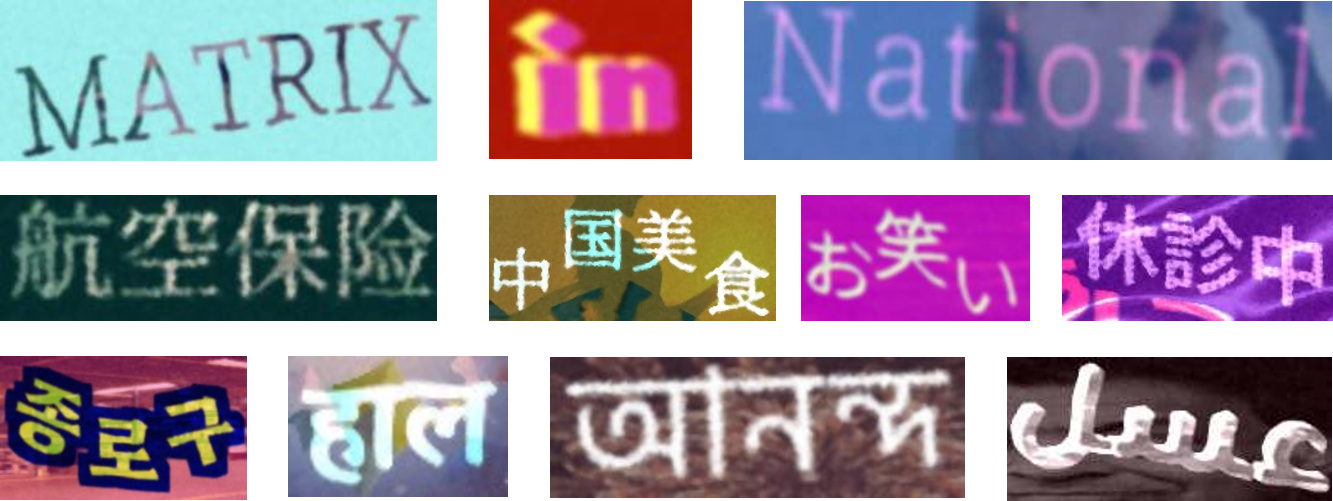}
    \label{fig:STIGER}}
    \hfill
    \subfloat[]
    {\includegraphics[width=0.46\linewidth, height=3cm]{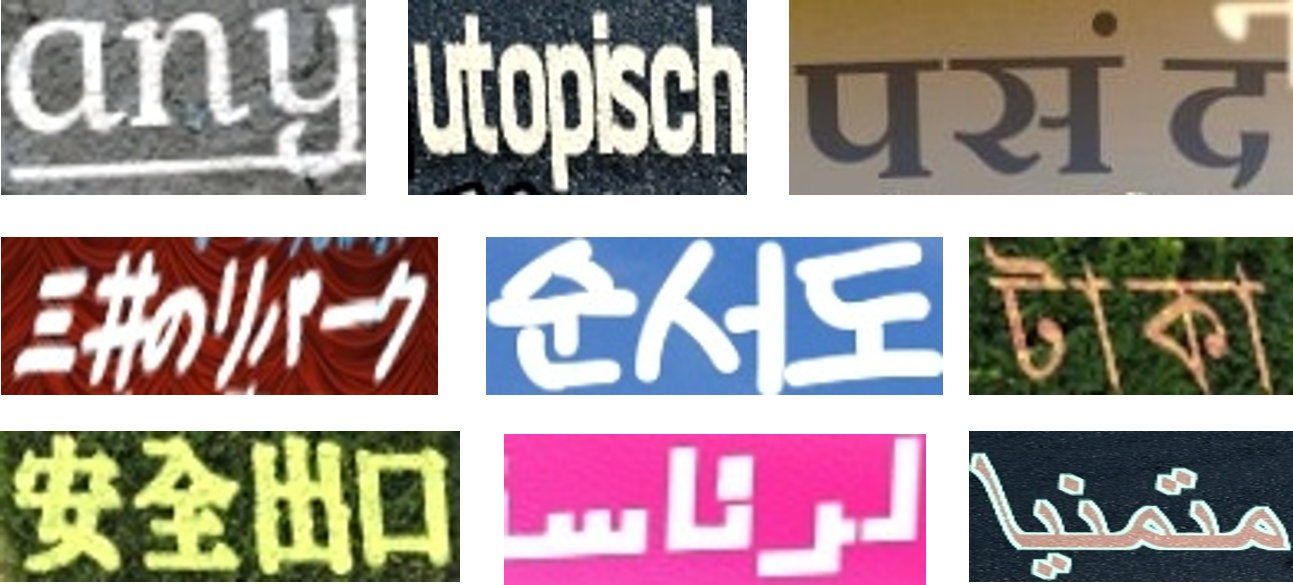}
    \label{fig:SMLT}}
    \caption{Examples of (a) STIGER~\cite{TIGER} and (b) SMLT~\cite{SynthMLT}.}
\end{figure}

\PAR{Synthetic Data Generated by Competitors} 
We use SynthTIGER (STIGER)~\cite{TIGER} and SMLT~\cite{SynthMLT} as competitors in our experiments.
Figures~\ref{fig:STIGER} and ~\ref{fig:SMLT} show examples of STIGER and SMLT, which are created using fonts.
Specifically, we generate STIGER using the default settings from the official code. 
To ensure a fair comparison, we modify the part of the code that randomly samples words from the word labels to instead select words sequentially from the beginning. 
We generate the same amount of data with STIGER as with CBC and CSC.
For SMLT, we use the pre-existing data generated for MLT19.

\PAR{Resource Requirements and Elapsed Time for Generation}
Our algorithm does not require high-performance computing; it can even generate the synthetic dataset on a laptop, though it would be somewhat time-consuming. 
The two time-consuming stages are the preprocessing stage, where materials are prepared (L3 of Algorithm~\ref{alg:CBC_CSC}), and the stage where synthetic data is generated by combining the materials (L10 of Algorithm~\ref{alg:CBC_CSC}).
Table~\ref{tab:preprocessing} shows the elapsed time (in hours) for preprocessing: collecting character boxes for CBC by cropping them from the data and collecting character segments for CSC by applying SAM to the data.
For SAM, we used an NVIDIA A100 GPU.

\begin{table}[t] 
    \tabcolsep=0.2cm  
    \centering
    \caption{
    Elapsed time (hours) of pre-processing for CBC and CSC.
    }
    \label{tab:preprocessing}
    \begin{tabular}{@{}l|c|c|c|c@{}}
        \toprule
         & M5His. & Kuzus. & ReCTS & MLT19 \\
        \midrule
        Number of char. images & 1.1M & 695K & 440K & 107K \\
        \midrule
        Collecting boxes for CBC & 1.5 & 0.4 & 0.3 & 0.5 \\
        Collecting segments for CSC & 10.6 & 6.6 & 4.4 & 3.5 \\
        \bottomrule
    \end{tabular}
\end{table}

\begin{table}[t]
    \tabcolsep=0.15cm
    \caption{Elapsed time (hours) for generating each synthetic dataset.
    Our simplified method CBC$_\mathrm{Only3}$ and CSC$_\mathrm{Only3}$ are significantly faster than the others.
    CBC$_\mathrm{Over15}$ and CSC$_\mathrm{Over15}$ adopt the STIGER's augmentations (over 15).
    Word and character counts denote the numbers of generated words and characters, respectively.
    }
    \vspace{-4mm}
    \centering
    \label{tab:comp-speed}
    \begin{tabular}[t]{@{}l|rrrr@{}}
        \toprule
        Data & M5His. & Kuzus. & ReCTS & MLT19 \\
        \midrule
        Word count & 300K & 300K & 300K & 381K \\
        Character count & 2.6M & 4.0M & 1.2M & 1.4M \\
        \midrule
        STIGER & 71.0 & 91.3 & 21.2 & 20.7 \\
        \midrule
        CBC$_\mathrm{Over15}$ & 17.0 & 20.4 & 10.4 & 11.5 \\
        CBC$_\mathrm{Only3}$ & 7.7 & 8.8 & 1.3 & 1.6 \\
        \midrule
        CSC$_\mathrm{Over15}$ & 16.0 & 18.8 & 10.1 & 12.2 \\
        CSC$_\mathrm{Only3}$ & 8.5 & 9.0 & 6.1 & 7.5  \\
        \bottomrule
    \end{tabular}
\end{table}

Table~\ref{tab:comp-speed} shows the elapsed time for generating each synthetic dataset.
CBC$_\mathrm{Over15}$ and CSC$_\mathrm{Over15}$ are generated using the STIGER's augmentations (over 15).
CBC$_\mathrm{Only3}$ and CSC$_\mathrm{Only3}$ represent our simplified method, which uses only 3 augmentations. 
Our simplified methods are significantly faster than CBC$_\mathrm{Over15}$, CSC$_\mathrm{Over15}$, and STIGER.
For example, in the case of Kuzushiji, CBC$_\mathrm{Only3}$ and CSC$_\mathrm{Only3}$ are approximately 10 times faster than STIGER and twice as fast as CBC$_\mathrm{Over15}$ and CSC$_\mathrm{Over15}$.
For Table~\ref{tab:comp-speed}, we used AMD EPYC 7642 48-Core Processors (2.3 GHz) and 1TB of RAM to generate synthetic data for each dataset.

\begin{table*}[t]
    \tabcolsep=0.13cm  
    \caption{
    Comparison of CBC, CSC, and CBSC.
    CSC contributes to performance improvements.
    }
    \centering
    \label{tab:CBC-CSC-CBSC}
    \vspace{-4mm}
     \begin{tabular}[t]{@{}l|rrrr|rrrr|rrrr@{}}
        \toprule
        & \multicolumn{4}{c|}{Model: CRNN~\cite{CRNN}} & \multicolumn{4}{c|}{Model: SVTR~\cite{SVTR}} & \multicolumn{4}{c}{Model: LISTER~\cite{LISTER}} \\ 
        Data & M5His. & Kuzus. & ReCTS & MLT19 & M5His. & Kuzus. & ReCTS & MLT19 & M5His. & Kuzus. & ReCTS & MLT19 \\
        \midrule
        CBC & 66.9 & 38.3 & 55.4 & 54.1 & 66.2 & 34.3 & 50.4 & 56.4 & 62.7 & 44.0 & 59.5 & 59.8 \\
        CSC & 63.2 & 37.0 & 61.0 & 52.1 & 66.5 & 44.6 & \textbf{62.2} & 52.6 & 67.0 & 58.3 & \textbf{69.8} & 55.8 \\
        \rowcolor{gray!15}
        CBSC & \textbf{67.8} & \textbf{41.6} & \textbf{62.1} & \textbf{56.9} & \textbf{70.5} & \textbf{46.4} & 60.9 & \textbf{57.7} & \textbf{68.3} & \textbf{62.6} & 69.2 & \textbf{60.8} \\
        \rowcolor{gray!15}
        $\mathrm{\Delta}$ from CBC & \hl{+0.9} & \hl{+2.7} & \hl{+6.7} & \hl{+2.8} & \hl{+4.3} & \hl{+12.1} & \hl{+10.5} & \hl{+1.3} & \hl{+5.6} & \hl{+18.6} & \hl{+9.7} & \hl{+1.0} \\ 
        \bottomrule
    \end{tabular}
\end{table*}

\subsection{Comparison among CBC, CSC, and CBSC}
Table~\ref{tab:CBC-CSC-CBSC} presents the results of using CBC, CSC, and CBSC. 
The performance of CBC was not significantly poor, demonstrating that CBC remains effective even on text data with complex backgrounds.
When comparing CBC and CSC, neither consistently outperforms the other; their effectiveness depends on the dataset and model used. 
However, CBSC consistently outperforms CBC. 
For instance, performance improved by at least 0.9\% on M5HisDoc with CRNN and by up to 18.6\% on Kuzushiji with LISTER. 
As part of CBSC, CSC contributes to these performance gains, indicating that reducing character-level background regions in combined images is effective.

We are confident that CSC is effective on its own, though its performance depends on roughly three factors. 
Let us analyze the results in detail.
\begin{enumerate}[label=(\arabic*),leftmargin=*, noitemsep]
    \item The complexity of the dataset’s background and efficacy of background reduction. 
In the case of M5HisDoc, although the background colors are varied, the backgrounds are not as complex as in scene text, so background reduction may not have been particularly helpful. 
In contrast, ReCTS contains a large amount of scene text with highly complex backgrounds, which is why CSC outperforms CBC, as reducing the background proves more beneficial.

    \item SAM's segmentation performance.
Although MLT19 is a scene text dataset, CSC did not outperform CBC, which may be due to SAM’s weaker segmentation performance on MLT19. 
The failure case ratio for other datasets was below 15\%, but for MLT19, it reached 32.6\% (see Table~\ref{tab:SAM-seg-eval} in the discussion for details). 
Since MLT19 is a multilingual dataset, segmenting characters in it may be more challenging than in other datasets.

    \item The more advanced the model, the better it seems to leverage CSC. 
In Kuzushiji's results, CSC underperforms CBC when using CRNN, which employs a relatively shallow CNN. 
However, with more advanced vision encoders, such as SVTR (which uses ViT) and LISTER (which uses FocalNet), CSC significantly outperforms CBC.
\end{enumerate}

Considering these three factors, the performance of CSC is reasonable, and we can conclude that CSC remains effective on its own.

\begin{table*}[t] 
    \tabcolsep=0.13cm  
    \caption{
    Comparison between real training data (Real) and CBSC.
    Performance improves significantly when using real data and CBSC together. 
    CBSC consists of 150K CBC and 150K CSC. 
    ``A$\rightarrow$B'' denotes fine-tuning on B after pre-training on A, and ``+'' indicates the union of datasets. 
    Higher values indicate better performance.
    }
    \centering
    \label{tab:Real-CBSC}
    \vspace{-4mm}
     \begin{tabular}[t]{@{}l|rrrr|rrrr|rrrr@{}}
        \toprule
        & \multicolumn{4}{c|}{Model: CRNN~\cite{CRNN}} & \multicolumn{4}{c|}{Model: SVTR~\cite{SVTR}} & \multicolumn{4}{c}{Model: LISTER~\cite{LISTER}} \\ 
        Data & M5His. & Kuzus. & ReCTS & MLT19 & M5His. & Kuzus. & ReCTS & MLT19 & M5His. & Kuzus. & ReCTS & MLT19 \\
        \midrule
        Real & 76.7 & 45.7 & 83.6 & 47.6 & 80.4 & 55.0 & 86.6 & 48.8 & 71.9 & 71.8 & 88.9 & 67.6 \\
        CBSC & 67.8 & 41.6 & 62.1 & 56.9 & 70.5 & 46.4 & 60.9 & 57.7 & 68.3 & 62.6 & 69.2 & 60.8 \\
        CBSC $\rightarrow$ Real & \textbf{79.9} & 54.7 & 86.8 & 66.5 & 83.9 & 66.5 & 89.8 & 70.4 & 73.2 & 79.3 & 89.1 & \textbf{75.5}  \\
        \rowcolor{gray!15}
        Real + CBSC & \textbf{79.9} & \textbf{55.2} & \textbf{87.9} & \textbf{69.2} & \textbf{84.3} & \textbf{67.8} & \textbf{90.4} & \textbf{71.2} & \textbf{78.9} & \textbf{80.4} & \textbf{90.1} & 73.0 \\ 
        \rowcolor{gray!15}
        $\mathrm{\Delta}$ from Real & \hl{+3.2} & \hl{+9.5} & \hl{+4.3} & \hl{+21.6} & \hl{+3.9} & \hl{+12.8} & \hl{+3.8} & \hl{+22.4} & \hl{+7.0} & \hl{+8.6} & \hl{+1.2} & \hl{+5.4} \\ 
        \bottomrule
    \end{tabular}
\end{table*}

\subsection{Comparison with Using Real Data Alone}
By comparing CBSC with real data, we assess whether CBSC contributes to improving the performance of models trained on real data. 
Table~\ref{tab:Real-CBSC} presents the results of using real data alongside CBSC. 
In most cases, real data outperforms CBSC, with the exception of MLT19. 
This performance gap may be due to the differences in appearance between real data and the combined images. 
These findings suggest that using CBSC alone may not necessarily improve performance.

In practical applications, real data and synthetic data are often used together. 
In the field of handwritten text recognition (HTR), where CBC is commonly employed, models are typically trained using both CBC and real data, rather than CBC alone. 
To the best of our knowledge, all papers utilizing CBC evaluate their results with combined datasets (Real+CBC) rather than CBC alone, as CBC is considered a type of data augmentation~\cite{shen2016method,wu2017handwritten,peng2019fast,zhu2020attention,xie2020high,liu2021searching,peng2022recognition}. 
Similarly, in scene text recognition (STR), multiple datasets are often used together for training~\cite{STRfewerlabels,PARSeq,Union14M}.

We demonstrate performance improvements when combining real data with CBSC. 
To achieve this, we conducted both fine-tuning and joint learning with real data. 
Joint learning refers to training the model on the union of multiple datasets. 
As shown in Table~\ref{tab:Real-CBSC}, fine-tuning or joint learning with real data consistently yields better performance than using real data alone. 
Notably, joint learning leads to greater improvements than fine-tuning. 
Performance increased by at least 1.2\% for ReCTS with LISTER and by up to 22.4\% for MLT19 with SVTR. 
These results demonstrate the effectiveness of CBSC.
The inclusion of combined images, even if they appear somewhat unnatural, may enhance the model’s robustness, contributing to improved performance.

\begin{table*}[t] 
    \tabcolsep=0.13cm  
    \caption{
    Comparison between CBSC and the existing method STIGER~\cite{TIGER}.
    CBSC complements STIGER. 
    CBSC-STIGER consists of 100K CBC, 100K CSC, and 100K STIGER.
    }
    \centering
    \label{tab:CBSC-STIGER}
    \vspace{-4mm}
     \begin{tabular}[t]{@{}l|rrrr|rrrr|rrrr@{}}
        \toprule
        & \multicolumn{4}{c|}{Model: CRNN~\cite{CRNN}} & \multicolumn{4}{c|}{Model: SVTR~\cite{SVTR}} & \multicolumn{4}{c}{Model: LISTER~\cite{LISTER}} \\ 
        Data & M5His. & Kuzus. & ReCTS & MLT19 & M5His. & Kuzus. & ReCTS & MLT19 & M5His. & Kuzus. & ReCTS & MLT19 \\
        \midrule
        CBSC & 67.8 & 41.6 & 62.1 & 56.9 & 70.5 & 46.4 & 60.9 & 57.7 & 68.3 & 62.6 & 69.2 & 60.8 \\
        STIGER & 47.3 & 15.7 & 80.4 & 61.4 & 55.2 & 17.5 & 83.9 & 65.9 & 51.2 & 19.2 & 81.3 & 66.6 \\
        \rowcolor{gray!15}
        CBSC-STIGER & 70.4 & 41.2 & 84.7 & 65.9 & 76.0 & 49.0 & 87.3 & 67.9 & 74.8 & 61.9 & 84.5 & 69.2 \\ 
        \rowcolor{gray!15}
        $\mathrm{\Delta}$ from STIGER & \hl{+23.1} & \hl{+25.5} & \hl{+4.3} & \hl{+4.5} & \hl{+20.8} & \hl{+31.5} & \hl{+3.4} & \hl{+2.0} & \hl{+23.6} & \hl{+42.7} & \hl{+3.2} & \hl{+2.6} \\
        \midrule
        CBSC $\rightarrow$ Real & 79.9 & 54.7 & 86.8 & 66.5 & 83.9 & 66.5 & 89.8 & 70.4 & 73.2 & 79.3 & 89.1 & 75.5 \\
        STIGER $\rightarrow$ Real & 78.5 & 50.3 & 87.4 & 66.2 & 83.4 & 64.0 & 90.4 & 71.8 & 69.1 & 70.4 & 89.0 & 76.1 \\
        \rowcolor{gray!15}
        CBSC-STIGER $\rightarrow$ Real & \textbf{80.2} & 55.0 & 87.9 & 68.7 & \textbf{84.7} & \textbf{68.0} & 90.7 & 72.6 & 76.0 & 78.0 & 89.0 & \textbf{76.5} \\
        \rowcolor{gray!15}
        $\mathrm{\Delta}$ from STIGER $\rightarrow$ Real & \hl{+1.7} & \hl{+4.7} & \hl{+0.5} & \hl{+2.5} & \hl{+1.3} & \hl{+4.0} & \hl{+0.3} & \hl{+0.8} & \hl{+6.9} & \hl{+7.6} & 0 & \hl{+0.4} \\ 
        \midrule
        Real + CBSC & 79.9 & \textbf{55.2} & 87.9 & 69.2 & 84.3 & 67.8 & 90.4 & 71.2 & 78.9 & \textbf{80.4} & 90.1 & 73.0 \\ 
        Real + STIGER & 78.1 & 49.9 & 88.3 & 68.2 & 83.0 & 62.2 & 91.0 & 71.9 & 73.3 & 71.2 & 90.1 & 74.2 \\ 
        \rowcolor{gray!15}
        Real + CBSC-STIGER & 80.1 & 55.1 & \textbf{88.8} & \textbf{69.5} & \textbf{84.7} & 67.3 & \textbf{91.3} & \textbf{72.9} & \textbf{79.1} & 78.3 & \textbf{90.5} & 74.9 \\ 
        \rowcolor{gray!15}
        $\mathrm{\Delta}$ from Real + STIGER & \hl{+2.0} & \hl{+5.2} & \hl{+0.5} & \hl{+1.3} & \hl{+1.7} & \hl{+5.1} & \hl{+0.3} & \hl{+1.0} & \hl{+5.8} & \hl{+7.1} & \hl{+0.4} & \hl{+0.7} \\ 
        \bottomrule
    \end{tabular}
\end{table*}

\begin{table}[t]
    \tabcolsep=0.15cm  
    \caption{
    Comparison between CBSC and SMLT on MLT19.
    CBSC outperforms SMLT and complements it. 
    CBSC-SMLT consists of 127K CBC, 127K CSC, and 127K SMLT.
    }
    \centering
    \label{tab:comp-SMLT}
    \vspace{-4mm}
     \begin{tabular}[t]{@{}l|rrr@{}}
        \toprule
        Data & CRNN & SVTR & LISTER \\
        \midrule
        CBSC & 56.9 & 57.7 & 60.8 \\
        SMLT & 52.4 & 55.0 & 57.7 \\
        \rowcolor{gray!15}
        CBSC-SMLT & 62.3 & 63.6 & 66.6 \\
        \rowcolor{gray!15}
        $\mathrm{\Delta}$ from SMLT & \hl{+9.9} & \hl{+8.6} & \hl{+8.9} \\
        \midrule
        CBSC $\rightarrow$ Real & 66.5 & 70.4 & 75.5 \\
        SMLT $\rightarrow$ Real & 66.0 & 70.6 & 75.0 \\
        \rowcolor{gray!15}
        CBSC-SMLT $\rightarrow$ Real & 68.8 & \textbf{71.9} & \textbf{76.7} \\
        \rowcolor{gray!15}
        $\mathrm{\Delta}$ from SMLT $\rightarrow$ Real & \hl{+2.8} & \hl{+1.3} & \hl{+1.7} \\
        \midrule
        Real + CBSC & \textbf{69.2} & 71.2 & 73.0 \\ 
        Real + SMLT & 63.3 & 67.8 & 71.2 \\ 
        \rowcolor{gray!15}
        Real + CBSC-SMLT & 67.6 & 71.3 & 74.0 \\ 
        \rowcolor{gray!15}
        $\mathrm{\Delta}$ from Real + SMLT & \hl{+4.3} & \hl{+3.5} & \hl{+2.8} \\
        \bottomrule
    \end{tabular}
\end{table}

\subsection{Comparison with Existing Synthetic Text Generators}
We demonstrate the effectiveness of CBSC by comparing it to two synthetic datasets generated by previous methods: (1) synthetic data we created using STIGER and (2) the well-known synthetic multilingual text dataset (SMLT~\cite{SynthMLT}), which was generated using another well-known synthetic text generator, SynthText~\cite{SynthText}.

Table~\ref{tab:CBSC-STIGER} presents the results of using CBSC and STIGER. 
When comparing STIGER and CBSC, CBSC outperforms STIGER on M5HisDoc and Kuzushiji. 
Since STIGER generates text images using fonts, this could be because M5HisDoc and Kuzushiji are historical handwritten datasets, for which suitable fonts were unavailable. 
On the other hand, STIGER performs better on ReCTS and MLT19, likely because these datasets contain text that can be more easily generated using fonts.

Using CBSC and STIGER together improves performance compared to using STIGER alone. 
For a fair comparison, we created 300K CBSC-STIGER, which consists of 100K CBC, 100K CSC, and 100K STIGER. 
Even when CBSC-STIGER is combined with real data, it outperforms the combination of real data and STIGER. 
These results indicate that CBSC complements the existing STIGER method.

Table~\ref{tab:comp-SMLT} shows the results of using CBSC and SMLT. 
Comparing CBSC and SMLT, CBSC performs better, with improvements of +4.5\% for CRNN, +2.7\% for SVTR, and +3.1\% for LISTER.
Similar to STIGER, CBSC complements SMLT. 
Using CBSC and SMLT together improves performance compared to using SMLT alone.

\subsection{Comparison of Augmentation Types}
Table~\ref{tab:result-aug} presents the results of using four methods: CBC and CSC with STIGER's extensive augmentations (over 15), denoted as CBC$_\mathrm{Over15}$ and CSC$_\mathrm{Over15}$, and our simplified approach, which uses only 3 augmentations, represented as CBC$_\mathrm{Only3}$ and CSC$_\mathrm{Only3}$.

We demonstrate that our simplified method, using only 3 augmentations, is highly effective. 
Overall, and somewhat unexpectedly, it performs better than methods with many augmentations in most cases, except for ReCTS. 
When combined with real data in CBSC, our method outperforms even in ReCTS. 
This suggests that sufficiently effective data can be generated by combining real character boxes and segments without the need for extensive artificial augmentations.

Let us analyze the results of Table~\ref{tab:result-aug} in detail. 
In the case of ReCTS, CBC$_\mathrm{Over15}$ and CSC$_\mathrm{Over15}$ perform better than our simplified method. 
This may be due to ReCTS containing many irregular texts, such as rotated or curved texts. 
As shown in Table~\ref{tab:comp-type-aug}, STIGER's augmentation types include a wide range of transformations, such as text extrusion, rotation, and curved text shapes.
These augmentations are believed to help recognize the irregular texts in ReCTS.
In contrast, our method uses only 3 augmentations and lacks such transformations. 
This explains why CBSC with over 15 augmentations outperforms CBSC with only 3 augmentations on ReCTS.

However, Real+CBSC$_\mathrm{Only3}$ surpasses Real+CBSC$_\mathrm{Over15}$ even on ReCTS, raising the question of why this occurs.
We assume this is due to (1) the model learning how to handle irregular texts from the real data, and (2) the augmentation effect of combining real characters being more impactful when fewer augmentation types are used.

\begin{table*}[t]
    \tabcolsep=0.15cm
    \caption{
    Comparison of combined images generated by CBC and CSC using STIGER augmentations (CBC$_\mathrm{Over15}$, CSC$_\mathrm{Over15}$, and CBSC$_\mathrm{Over15}$) and our simplified augmentations (CBC$_\mathrm{Only3}$, CSC$_\mathrm{Only3}$, and CBSC$_\mathrm{Only3}$).
    Despite the simplicity of our method, it unexpectedly performs better in most cases, except for ReCTS.
    }
    \centering
    \vspace{-4mm}
    \label{tab:result-aug}
    \begin{tabular}[t]{@{}l|rrrr|rrrr|rrrr@{}}
        \toprule
        & \multicolumn{4}{c|}{Model: CRNN~\cite{CRNN}} & \multicolumn{4}{c|}{Model: SVTR~\cite{SVTR}} & \multicolumn{4}{c}{Model: LISTER~\cite{LISTER}} \\ 
        Data & M5His. & Kuzus. & ReCTS & MLT19 & M5His. & Kuzus. & ReCTS & MLT19 & M5His. & Kuzus. & ReCTS & MLT19 \\
        \midrule
        CBC$_\mathrm{Over15}$ & 57.2 & 32.1 & 76.3 & 47.2 & 67.4 & 44.2 & 79.9 & 51.2 & 66.0 & 49.3 & 74.8 & 50.0 \\
        CBC$_\mathrm{Only3}$ & 66.9 & 38.3 & 55.4 & 54.1 & 66.2 & 34.3 & 50.4 & 56.4 & 62.7 & 44.0 & 59.5 & 59.8 \\
        \midrule
        CSC$_\mathrm{Over15}$ & 57.2 & 32.2 & 79.7 & 47.3 & 66.3 & 45.5 & 83.1 & 51.7 & 67.5 & 43.3 & 79.0 & 51.3 \\
        CSC$_\mathrm{Only3}$ & 63.2 & 37.0 & 61.0 & 52.1 & 66.5 & 44.6 & 62.2 & 52.6 & 67.0 & 58.3 & 69.8 & 55.8 \\
        \midrule
        CBSC$_\mathrm{Over15}$ & 58.0 & 33.5 & 79.6 & 49.7 & 67.7 & 45.7 & 82.6 & 55.2 & 69.7 & 51.4 & 77.9 & 48.6 \\
        CBSC$_\mathrm{Only3}$ & 67.8 & 41.6 & 62.1 & 56.9 & 70.5 & 46.4 & 60.9 & 57.7 & 68.3 & 62.6 & 69.2 & 60.8\\
        \midrule
        Real + CBSC$_\mathrm{Over15}$ & 76.0 & 50.9 & 86.5 & 61.6 & 81.6 & 64.6 & 90.0 & 66.2 & \textbf{78.9} & 70.4 & 88.2 & 68.9 \\
        Real + CBSC$_\mathrm{Only3}$ & \textbf{79.9} & \textbf{55.2} & \textbf{87.9} & \textbf{69.2} & \textbf{84.3} & \textbf{67.8} & \textbf{90.4} & \textbf{71.2} & \textbf{78.9} & \textbf{80.4} & \textbf{90.1} & \textbf{73.0} \\
        \bottomrule
    \end{tabular}
\end{table*}

\subsection{Ablation Study on Background Texture}
Table~\ref{tab:BT} presents the ablation study on background texture. 
When no background texture is used, a simple white background serves as the word-level background. 
Overall, incorporating background textures significantly improves performance. 
These results demonstrate that diverse background textures are crucial for handling complex real-world backgrounds.

\begin{table*}[t]
    \tabcolsep=0.15cm
    \caption{
    Ablation study on background texture (BT).
    These results indicate that a variety of background textures is essential for recognizing text with complex backgrounds. 
    Note that CBC does not use word-level backgrounds for ReCTS and MLT19; it only applies word-level backgrounds when generating vertical text for M5HisDoc and Kuzushiji.    
    }
    \centering
    \vspace{-4mm}
    \label{tab:BT}
    \begin{tabular}[t]{@{}l|rrrr|rrrr|rrrr@{}}
        \toprule
        & \multicolumn{4}{c|}{Model: CRNN~\cite{CRNN}} & \multicolumn{4}{c|}{Model: SVTR~\cite{SVTR}} & \multicolumn{4}{c}{Model: LISTER~\cite{LISTER}} \\ 
        Data & M5His. & Kuzus. & ReCTS & MLT19 & M5His. & Kuzus. & ReCTS & MLT19 & M5His. & Kuzus. & ReCTS & MLT19 \\
        \midrule
        CBC w/o BT & 64.0 & 21.1 & $-$ & $-$ & 56.1 & 7.9 & $-$ & $-$ & 58.6 & 14.9 & $-$ & $-$ \\
        CBC & 66.9 & 38.3 & $-$ & $-$ & 66.2 & 34.3 & $-$ & $-$ & 62.7 & 44.0 & $-$ & $-$ \\
        \midrule
        CSC w/o BT & 57.2 & 20.6 & 33.9 & 38.8 & 48.1 & 12.3 & 31.5 & 39.3 & 51.4 & 12.8 & 43.6 & 41.5 \\
        CSC & 63.2 & 37.0 & 61.0 & 52.1 & 66.5 & 44.6 & 62.2 & 52.6 & 67.0 & 58.3 & 69.8 & 55.8 \\
        \bottomrule
    \end{tabular}
\end{table*}

\section{Discussion}\label{sec:discussion}
\noindent\textbf{Why Does CBSC Work?}
Although the appearance of the combined images differs from real data, CBSC's performance is not significantly lower than that of real data. 
In the case of MLT19, CBSC even outperforms real data.
These results suggest that \textit{training data may not always need to exactly resemble real data.} 
We believe the key knowledge for text recognition lies in distinguishing character areas within the image. 
This essential knowledge can still be learned from combined images, despite their differing appearance from real data.

\PARt{Why Is CBSC Effective?}
CBSC improves performance when fine-tuning or jointly learning with real data. 
Since the appearance of the combined images differs from real data, \textit{training on these images forces the model to learn how to distinguish character areas, even in atypical images.}
This likely enhances the model’s robustness and leads to improved performance.

\PARt{The Impact of Character Segmentation Errors on Text Recognition}
Character segmentation errors can negatively affect text recognition performance. 
SAM’s segmentation is not flawless, and its performance on low-resource text datasets may be even lower due to the rarity of the data in these datasets.

Since almost all existing text datasets do not include segmentation annotations for each character, conducting a quantitative analysis of segmentation errors is difficult. 
In this context, to evaluate SAM's segmentation performance, we sampled 1,000 examples from each dataset and manually checked whether the segmentation succeeded or failed. 
Table~\ref{tab:SAM-seg-eval} shows the results. 
The failure rate for M5HisDoc, Kuzushiji, and ReCTS is around 12\% to 14\%, while MLT19 has a higher failure rate of 32.6\%. 
This higher rate in MLT19 may be due to its multilingual nature, making character segmentation more challenging compared to the other datasets.

Since existing text datasets do not provide ground truth for segmented characters, it is difficult to quantitatively analyze the impact of segmentation errors. 
However, our results indicate that CSC remains effective despite these errors, and we firmly believe our findings are still meaningful. 
Many datasets, such as ImageNet~\cite{deng2009imagenet} and LAION~\cite{schuhmann2022laion}, typically include some noisy data. 
Nevertheless, numerous studies successfully develop effective algorithms using these datasets, and such research remains valuable. 
Similarly, despite the presence of noisy data in our materials, demonstrating that CSC is still effective under these conditions is significant. 
Moreover, we expect that reducing segmentation errors will further improve STR accuracy, as evidenced by CSC’s superior performance compared to CBC on ReCTS, though CSC's performance on MLT19 is lower than CBC’s.

\begin{table}[th] 
    \tabcolsep=0.2cm  
    \centering
    \caption{
    The ratio of success and failure cases of segmented characters by SAM~\cite{SAM}. 
    We manually checked 1,000 samples from each dataset.
    }
    \label{tab:SAM-seg-eval}
    \begin{tabular}{@{}l|c|c|c|c@{}}
        \toprule
        Count type & M5His. & Kuzus. & ReCTS & MLT19 \\
        \midrule
        Success case (\%) & 86.9 & 88.1 & 85.7 & 67.4 \\
        Failure case (\%) & 13.1 & 11.9 & 14.3 & 32.6 \\
        \bottomrule
    \end{tabular}
\end{table}

\PARt{Generation Methods of GANs and Diffusion Models}
Our work differs from the widely-used GAN and diffusion-based text generation methods in two key aspects.
(1) The objective is different.
GANs and diffusion-based models primarily aim to generate highly realistic images, not to produce data specifically for training scene text recognition (STR) models. 
To the best of our knowledge, no existing papers report using their generated data for STR training.
Additionally, generating images via GANs or diffusion models tends to be time-consuming. 
For instance, TextDiffuser-2~\cite{textdiffuser2} reports that generating a single image using an A100 GPU takes 6 seconds, while \textit{our CSC method generates a single word image in just 0.15 seconds, even without GPU support.}

(2) GAN and diffusion-based models typically require large amounts of training data. 
For instance, TextStyleBrush~\cite{krishnan2023textstylebrush} is trained on over 800K synthetic samples, and SceneTextGen~\cite{SceneTextGen} and TextDiffuser-2~\cite{textdiffuser2} utilize real image-text data sets of 10 million samples. 
In contrast, our work focuses on efficiently utilizing small datasets when large-scale training data is unavailable.

\PAR{Limitation}
While CBC and CSC have proven to be effective on low-resource text datasets, the biggest limitation is that they require character-level annotations to obtain character boxes or segments. 
However, fortunately, providing character-level annotations for datasets of several thousand samples, rather than datasets containing millions of samples, may not be as burdensome as expected. 
Moreover, even with a few thousand character-level annotations, it is possible to generate a large and diverse set of CBC and CSC samples.

In this study, we focused on the background and proposed CSC. 
Both CBC and CSC preserve the distinct shape and color of each character. 
The key difference in CSC is that we aim to remove only the background elements. 
In other words, neither CBC nor CSC can reduce the variations in text shape and color across characters.

\section{Conclusion}\label{sec:conclusion}
Recognizing text in low-resource datasets remains a challenge. 
We have demonstrated that CBSC, the union of CBC and CSC, is effective across four low-resource datasets, even for text with complex backgrounds. 
When real data is combined with CBSC, performance consistently exceeds that of using real data alone.
Furthermore, we have shown that our simplified methods can quickly generate effective synthetic data. 
We hope this work contributes to advancing text recognition on low-resource datasets.


\bibliographystyle{IEEEtran}
\bibliography{main}

@String(CVPR  = {IEEE Conf. Comput. Vis. Pattern Recog.})

@String(ICCV  = {Int. Conf. Comput. Vis.})

@String(ECCV  = {Eur. Conf. Comput. Vis.})

@String(NeurIPS = {Adv. Neural Inform. Process. Syst.})

@String(ICLR  = {Int. Conf. Learn. Represent.})

@String(ACCV  = {Asian Conf. Comput. Vis.})

@String(AAAI  = {AAAI})

@String(IJCAI = {IJCAI})

@String(ICASSP=	{ICASSP})

@String(TMM   = {IEEE Trans. Multimedia})

@String(ACMMM = {ACM Int. Conf. Multimedia})

@String(CVPR  = {CVPR})

@String(ICCV  = {ICCV})

@String(ECCV  = {ECCV})

@String(NeurIPS = {NeurIPS})

@String(ICLR  = {ICLR})

@String(ACCV  = {ACCV})

@String(TMM   =	{IEEE TMM})

@String(ACMMM = {ACM MM})

@InProceedings{MJSynth,
  author       = "Jaderberg, Max and Simonyan, Karen and Vedaldi, Andrea and Zisserman, Andrew",
  title        = "Synthetic Data and Artificial Neural Networks for Natural Scene Text Recognition",
  booktitle    = "Workshop on Deep Learning, NeurIPS",
  year         = "2014",
}

@InProceedings{SynthText,
            author       = "Gupta, Ankush and Vedaldi, Andrea and Zisserman, Andrew",
            title        = "Synthetic Data for Text Localisation in Natural Images",
            booktitle    = "CVPR",
            year         = "2016",
          }

@inproceedings{SynthMLT,
  title={E2E-MLT-an unconstrained end-to-end method for multi-language scene text},
  author={Bu{\v{s}}ta, Michal and Patel, Yash and Matas, Jiri},
  booktitle={ACCV},
  year={2018},
}

@inproceedings{TIGER,
  title={SynthTIGER: Synthetic Text Image GEneratoR Towards Better Text Recognition Models},
  author={Yim, Moonbin and Kim, Yoonsik and Cho, Han-Cheol and Park, Sungrae},
  booktitle={International Conference on Document Analysis and Recognition (ICDAR)},
  year={2021},
}

@inproceedings{ArT,
  title={ICDAR2019 Robust Reading Challenge on Arbitrary-Shaped Text-RRC-ArT},
  author={Chng, Chee Kheng and Liu, Yuliang and Sun, Yipeng and Ng, Chun Chet and Luo, Canjie and Ni, Zihan and Fang, ChuanMing and Zhang, Shuaitao and Han, Junyu and Ding, Errui and others},
  booktitle={International Conference on Document Analysis and Recognition (ICDAR)},
  year={2019},
}

@inproceedings{LSVT,
  title={ICDAR 2019 Competition on Large-Scale Street View Text with Partial Labeling-RRC-LSVT},
  author={Sun, Yipeng and Ni, Zihan and Chng, Chee-Kheng and Liu, Yuliang and Luo, Canjie and Ng, Chun Chet and Han, Junyu and Ding, Errui and Liu, Jingtuo and Karatzas, Dimosthenis and others},
  booktitle={International Conference on Document Analysis and Recognition (ICDAR)},
  year={2019},
}

@inproceedings{MLT19,
  title={ICDAR2019 robust reading challenge on multi-lingual scene text detection and recognition—RRC-MLT-2019},
  author={Nayef, Nibal and Patel, Yash and Busta, Michal and Chowdhury, Pinaki Nath and Karatzas, Dimosthenis and Khlif, Wafa and Matas, Jiri and Pal, Umapada and Burie, Jean-Christophe and Liu, Cheng-lin and others},
  booktitle={International Conference on Document Analysis and Recognition (ICDAR)},
  year={2019},
}

@inproceedings{ReCTS,
  title={ICDAR 2019 robust reading challenge on reading chinese text on signboard},
  author={Zhang, Rui and Zhou, Yongsheng and Jiang, Qianyi and Song, Qi and Li, Nan and Zhou, Kai and Wang, Lei and Wang, Dong and Liao, Minghui and Yang, Mingkun and others},
  booktitle={International Conference on Document Analysis and Recognition (ICDAR)},
  year={2019},
}

@article{super-convergence,
author = {Leslie N. Smith and Nicholay Topin},
title = {{Super-convergence: very fast training of neural networks using large learning rates}},
journal = {AI/ML for MDO},
year = {2019},
}

@InProceedings{VGG,
  title={Very deep convolutional networks for large-scale image recognition},
  author={Simonyan, Karen and Zisserman, Andrew},
  booktitle={ICLR},
  year={2015}
}

@inproceedings{ResNet,
  title={Deep residual learning for image recognition},
  author={He, Kaiming and Zhang, Xiangyu and Ren, Shaoqing and Sun, Jian},
  booktitle={CVPR},
  year={2016}
}

@article{CRNN,
  title={An end-to-end trainable neural network for image-based sequence recognition and its application to scene text recognition},
  author={Shi, Baoguang and Bai, Xiang and Yao, Cong},
  journal={TPAMI},
  year={2016},
}

@inproceedings{FAN,
  title={Focusing Attention: Towards Accurate Text Recognition in Natural Images},
  author={Cheng, Zhanzhan and Bai, Fan and Xu, Yunlu and Zheng, Gang and Pu, Shiliang and Zhou, Shuigeng},
  booktitle={ICCV},
  year={2017},
}

@article{ASTER,
  title={Aster: An attentional scene text recognizer with flexible rectification},
  author={Shi, Baoguang and Yang, Mingkun and Wang, Xinggang and Lyu, Pengyuan and Yao, Cong and Bai, Xiang},
  journal={TPAMI},
  year={2018},
}

@inproceedings{TRBA,
  title={What Is Wrong With Scene Text Recognition Model Comparisons? Dataset and Model Analysis},
  author={Baek, Jeonghun and Kim, Geewook and Lee, Junyeop and Park, Sungrae and Han, Dongyoon and Yun, Sangdoo and Oh, Seong Joon and Lee, Hwalsuk},
  booktitle = {ICCV},
  year={2019},
}

@inproceedings{satrn,
  title={On Recognizing Texts of Arbitrary Shapes with 2D Self-Attention},
  author={Lee, Junyeop and Park, Sungrae and Baek, Jeonghun  and Oh, Seong Joon and Kim, Seonghyeon and Lee, Hwalsuk},
  year={2020},
  booktitle={Workshop on Text and Documents in the Deep Learning Era, CVPR},
}

@inproceedings{TextOCR,
    title={{TextOCR}: Towards large-scale end-to-end reasoning for arbitrary-shaped scene text},
    author={Singh, Amanpreet and Pang, Guan and Toh, Mandy and Huang, Jing and Galuba, Wojciech and Hassner, Tal},
    booktitle={CVPR},
    year={2021}
}

@inproceedings{STRfewerlabels,
  title={What If We Only Use Real Datasets for Scene Text Recognition? Toward Scene Text Recognition With Fewer Labels},
  author={Baek, Jeonghun and Matsui, Yusuke and Aizawa, Kiyoharu},
  booktitle={CVPR},
  year={2021}
}

@inproceedings{ABINet,
  title={Read Like Humans: Autonomous, Bidirectional and Iterative Language Modeling for Scene Text Recognition},
  author={Fang, Shancheng and Xie, Hongtao and Wang, Yuxin and Mao, Zhendong and Zhang, Yongdong},
  booktitle={CVPR},
  year={2021}
}

@InProceedings{PARSeq,
  title={Scene Text Recognition with Permuted Autoregressive Sequence Models},
  author={Bautista, Darwin and Atienza, Rowel},
  booktitle={ECCV},
  year={2022},
}

@inproceedings{HierText,
  title={Towards End-to-End Unified Scene Text Detection and Layout Analysis},
  author={Long, Shangbang and Qin, Siyang and Panteleev, Dmitry and Bissacco, Alessandro and Fujii, Yasuhisa and Raptis, Michalis},
  booktitle={CVPR},
  year={2022}
}

@inproceedings{Transformer,
  title={Attention is all you need},
  author={Vaswani, Ashish and Shazeer, Noam and Parmar, Niki and Uszkoreit, Jakob and Jones, Llion and Gomez, Aidan N and Kaiser, {\L}ukasz and Polosukhin, Illia},
  booktitle={NeurIPS},
  year={2017}
}

@article{Lu2021MASTER,
  title={{MASTER}: Multi-Aspect Non-local Network for Scene Text Recognition},
  author={Ning Lu and Wenwen Yu and Xianbiao Qi and Yihao Chen and Ping Gong and Rong Xiao and Xiang Bai},
  journal={Pattern Recognition},
  year={2021}
}

@inproceedings{SVTR,
  title={SVTR: Scene Text Recognition with a Single Visual Model},
  author={Du, Yongkun and Chen, Zhineng and Jia, Caiyan and Yin, Xiaoting and Zheng, Tianlun and Li, Chenxia and Du, Yuning and Jiang, Yu-Gang},
  booktitle={IJCAI},
  year={2022}
}

@inproceedings{huang2021multiplexed,
  title={A multiplexed network for end-to-end, multilingual OCR},
  author={Huang, Jing and Pang, Guan and Kovvuri, Rama and Toh, Mandy and Liang, Kevin J and Krishnan, Praveen and Yin, Xi and Hassner, Tal},
  booktitle={CVPR},
  year={2021}
}

@inproceedings{ViT,
  title={An image is worth 16x16 words: Transformers for image recognition at scale},
  author={Dosovitskiy, Alexey and Beyer, Lucas and Kolesnikov, Alexander and Weissenborn, Dirk and Zhai, Xiaohua and Unterthiner, Thomas and Dehghani, Mostafa and Minderer, Matthias and Heigold, Georg and Gelly, Sylvain and Uszkoreit, Jakob and Houlsby, Neil},
  booktitle={ICLR},
  year={2021}
}

@inproceedings{MRN,
  title={MRN: Multiplexed Routing Network for Incremental Multilingual Text Recognition},
  author={Zheng, Tianlun and Chen, Zhineng and Huang, BingChen and Zhang, Wei and Jiang, Yu-Gang},
  booktitle={ICCV},
  year={2023}
}

@inproceedings{Union14M,
      title={Revisiting Scene Text Recognition: A Data Perspective}, 
      author={Qing Jiang and Jiapeng Wang and Dezhi Peng and Chongyu Liu and Lianwen Jin},
      booktitle={ICCV},
      year={2023},
}

@inproceedings{SAM,
  title={Segment Anything},
  author={Kirillov, Alexander and Mintun, Eric and Ravi, Nikhila and Mao, Hanzi and Rolland, Chloe and Gustafson, Laura and Xiao, Tete and Whitehead, Spencer and Berg, Alexander C. and Lo, Wan-Yen and Doll{\'a}r, Piotr and Girshick, Ross},
  booktitle={ICCV},
  year={2023}
}

@inproceedings{IntelOCR,
  title={Open images v5 text annotation and yet another mask text spotter},
  author={Krylov, Ilya and Nosov, Sergei and Sovrasov, Vladislav},
  booktitle={ACML},
  year={2021},
}

@inproceedings{LISTER,
  title={LISTER:  Neighbor Decoding for Length-Insensitive Scene Text Recognition},
  author={Changxu Cheng and Peng Wang and Cheng Da and Qi Zheng and Cong Yao},
  booktitle={ICCV},
  year={2023}
}

@InProceedings{Guan_2023_ICCV_CCD,
    author    = {Guan, Tongkun and Shen, Wei and Yang, Xue and Feng, Qi and Jiang, Zekun and Yang, Xiaokang},
    title     = {Self-Supervised Character-to-Character Distillation for Text Recognition},
    booktitle = {ICCV},
    year      = {2023},
}

@inproceedings{DiG,
  author    = {Mingkun Yang and
               Minghui Liao and
               Pu Lu and
               Jing Wang and
               Shenggao Zhu and
               Hualin Luo and
               Qi Tian and
               Xiang Bai},
  title     = {Reading and Writing: Discriminative and Generative Modeling for Self-Supervised
               Text Recognition},
  booktitle = {ACMMM},
  year      = {2022},
}

@inproceedings{baek2023CLLSTR,
  title={Cross-Lingual Learning in Multilingual Scene Text Recognition},
  author={Baek, Jeonghun and Matsui, Yusuke and Aizawa, Kiyoharu},
  booktitle={ICASSP},
  year={2024}
}

@inproceedings{adamw,
title={Decoupled Weight Decay Regularization},
author={Ilya Loshchilov and Frank Hutter},
booktitle={ICLR},
year={2019},
}

@inproceedings{M5HisDoc,
  title={M5HisDoc: A Large-scale Multi-style Chinese Historical Document Analysis Benchmark},
  author={Shi, Yongxin and Liu, Chongyu and Peng, Dezhi and Jian, Cheng and Huang, Jiarong and Jin, Lianwen},
  booktitle={NeurIPS Datasets and Benchmarks Track},
  year={2023}
}

@inproceedings{Kuzushiji,
  title={Deep Learning for Classical Japanese Literature},
  author={Clanuwat, Tarin and Bober-Irizar, Mikel and Kitamoto, Asanobu and Lamb, Alex and Yamamoto, Kazuaki and Ha, David},
  booktitle={NeurIPS Workshop on Machine Learning for Creativity and Design},
  year={2018}
}

@inproceedings{CTPN,
  title={Detecting text in natural image with connectionist text proposal network},
  author={Tian, Zhi and Huang, Weilin and He, Tong and He, Pan and Qiao, Yu},
  booktitle={ECCV},
  year={2016},
}

@inproceedings{CASIA-HWDB,
  title={CASIA online and offline Chinese handwriting databases},
  author={Liu, Cheng-Lin and Yin, Fei and Wang, Da-Han and Wang, Qiu-Feng},
  booktitle={International Conference on Document Analysis and Recognition (ICDAR)},
  year={2011},
}

@inproceedings{shen2016method,
  title={A method of synthesizing handwritten chinese images for data augmentation},
  author={Shen, Xi and Messina, Ronaldo},
  booktitle={International Conference on Frontiers in Handwriting Recognition (ICFHR)},
  year={2016},
}

@inproceedings{wu2017handwritten,
  title={Handwritten Chinese text recognition using separable multi-dimensional recurrent neural network},
  author={Wu, Yi-Chao and Yin, Fei and Chen, Zhuo and Liu, Cheng-Lin},
  booktitle={International Conference on Document Analysis and Recognition (ICDAR)},
  year={2017}
}

@inproceedings{peng2019fast,
  title={A fast and accurate fully convolutional network for end-to-end handwritten Chinese text segmentation and recognition},
  author={Peng, Dezhi and Jin, Lianwen and Wu, Yaqiang and Wang, Zhepeng and Cai, Mingxiang},
  booktitle={International Conference on Document Analysis and Recognition (ICDAR)},
  year={2019},
}

@inproceedings{zhu2020attention,
  title={Attention combination of sequence models for handwritten Chinese text recognition},
  author={Zhu, Zheng-Yu and Yin, Fei and Wang, Da-Han},
  booktitle={International Conference on Frontiers in Handwriting Recognition (ICFHR)},
  year={2020},
}

@inproceedings{xie2020high,
  title={High performance offline handwritten Chinese text recognition with a new data preprocessing and augmentation pipeline},
  author={Xie, Canyu and Lai, Songxuan and Liao, Qianying and Jin, Lianwen},
  booktitle={Document Analysis Systems (DAS)},
  year={2020},
}

@inproceedings{liu2021searching,
  title={Searching from the prediction of visual and language model for handwritten Chinese text recognition},
  author={Liu, Brian and Sun, Weicong and Kang, Wenjing and Xu, Xianchao},
  booktitle={International Conference on Document Analysis and Recognition (ICDAR)},
  year={2021},
}

@article{peng2022recognition,
  title={Recognition of handwritten Chinese text by segmentation: A segment-annotation-free approach},
  author={Peng, Dezhi and Jin, Lianwen and Ma, Weihong and Xie, Canyu and Zhang, Hesuo and Zhu, Shenggao and Li, Jing},
  journal={TMM},
  year={2022},
}

@inproceedings{kondate,
  title={A Database of On-Line Handwritten Mixed Objects Named" Kondate"},
  author={Matsushita, Tomohisa and Nakagawa, Masaki},
  booktitle={International Conference on Frontiers in Handwriting Recognition (ICFHR)},
  year={2014},
}

@inproceedings{ly2018training,
  title={Training an end-to-end model for offline handwritten Japanese text recognition by generated synthetic patterns},
  author={Ly, Nam Tuan and Nguyen, Cuong Tuan and Nakagawa, Masaki},
  booktitle={International Conference on Frontiers in Handwriting Recognition (ICFHR)},
  year={2018},
}

@inproceedings{WACV2022Low,
  title={One-shot compositional data generation for low resource handwritten text recognition},
  author={Souibgui, Mohamed Ali and Biten, Ali Furkan and Dey, Sounak and Forn{\'e}s, Alicia and Kessentini, Yousri and Gomez, Lluis and Karatzas, Dimosthenis and Llad{\'o}s, Josep},
  booktitle={WACV},
  year={2022}
}

@article{moran,
  author    = {Canjie Luo and Lianwen Jin and Zenghui Sun},
  title     = {MORAN: A Multi-Object Rectified Attention Network for Scene Text Recognition},
  journal   = {Pattern Recognition}, 
  year      = {2019},
}

@article{focalnet,
  title={Focal modulation networks},
  author={Yang, Jianwei and Li, Chunyuan and Dai, Xiyang and Gao, Jianfeng},
  journal={NeurIPS},
  year={2022}
}

@inproceedings{guan2023SIGA,
  title={Self-Supervised Implicit Glyph Attention for Text Recognition},
  author={Guan, Tongkun and Gu, Chaochen and Tu, Jingzheng and Yang, Xue and Feng, Qi and Zhao, Yudi and Shen, Wei},
  booktitle={CVPR},
  year={2023}
}

@inproceedings{aberdam2021seqclr,
  title={Sequence-to-sequence contrastive learning for text recognition},
  author={Aberdam, Aviad and Litman, Ron and Tsiper, Shahar and Anschel, Oron and Slossberg, Ron and Mazor, Shai and Manmatha, R and Perona, Pietro},
  booktitle={CVPR},
  year={2021}
}

@inproceedings{HIP2023Ciphered,
author = {Souibgui, Mohamed Ali and Torras, Pau and Chen, Jialuo and Forn\'{e}s, Alicia},
title = {An Evaluation of Handwritten Text Recognition Methods for Historical Ciphered Manuscripts},
year = {2023},
booktitle = {International Workshop on Historical Document Imaging and Processing},
}

@inproceedings{li2023trocr,
  title={Trocr: Transformer-based optical character recognition with pre-trained models},
  author={Li, Minghao and Lv, Tengchao and Chen, Jingye and Cui, Lei and Lu, Yijuan and Florencio, Dinei and Zhang, Cha and Li, Zhoujun and Wei, Furu},
  booktitle={AAAI},
  year={2023}
}

@article{marti2002iam,
  title={The IAM-database: an English sentence database for offline handwriting recognition},
  author={Marti, U-V and Bunke, Horst},
  journal={International Journal on Document Analysis and Recognition},
  year={2002},
}

@article{megyesi2020decryptionCipher,
  title={Decryption of historical manuscripts: the decrypt project},
  author={Megyesi, Be{\'a}ta and Esslinger, Bernhard and Forn{\'e}s, Alicia and Kopal, Nils and L{\'a}ng, Benedek and Lasry, George and Leeuw, Karl de and Pettersson, Eva and Wacker, Arno and Waldisp{\"u}hl, Michelle},
  journal={Cryptologia},
  year={2020},
}

@inproceedings{yu2023icdarSeal,
  title={ICDAR 2023 Competition on Reading the Seal Title},
  author={Yu, Wenwen and Liu, Mingyu and Chen, Mingrui and Lu, Ning and Wen, Yinlong and Liu, Yuliang and Karatzas, Dimosthenis and Bai, Xiang},
  booktitle={International Conference on Document Analysis and Recognition (ICDAR)},
  year={2023},
}

@inproceedings{deng2009imagenet,
  title={Imagenet: A large-scale hierarchical image database},
  author={Deng, Jia and Dong, Wei and Socher, Richard and Li, Li-Jia and Li, Kai and Fei-Fei, Li},
  booktitle={CVPR},
  year={2009},
}

@article{schuhmann2022laion,
  title={Laion-5b: An open large-scale dataset for training next generation image-text models},
  author={Schuhmann, Christoph and Beaumont, Romain and Vencu, Richard and Gordon, Cade and Wightman, Ross and Cherti, Mehdi and Coombes, Theo and Katta, Aarush and Mullis, Clayton and Wortsman, Mitchell and others},
  journal={NeurIPS},
  year={2022}
}

@inproceedings{textdiffuser2,
  title={Textdiffuser-2: Unleashing the power of language models for text rendering},
  author={Chen, Jingye and Huang, Yupan and Lv, Tengchao and Cui, Lei and Chen, Qifeng and Wei, Furu},
  booktitle={ECCV},
  year={2024}
}

@article{krishnan2023textstylebrush,
  title={Textstylebrush: transfer of text aesthetics from a single example},
  author={Krishnan, Praveen and Kovvuri, Rama and Pang, Guan and Vassilev, Boris and Hassner, Tal},
  journal={TPAMI},
  year={2023},
}

@inproceedings{SceneTextGen,
  title={Layout-agnostic scene text image synthesis with diffusion models},
  author={Zhangli, Qilong and Jiang, Jindong and Liu, Di and Yu, Licheng and Dai, Xiaoliang and Ramchandani, Ankit and Pang, Guan and Metaxas, Dimitris N and Krishnan, Praveen},
  booktitle={CVPR},
  year={2024},
}

\vspace{-4mm}

\begin{IEEEbiography}[{\includegraphics[width=1in,height=1.25in,clip,keepaspectratio]{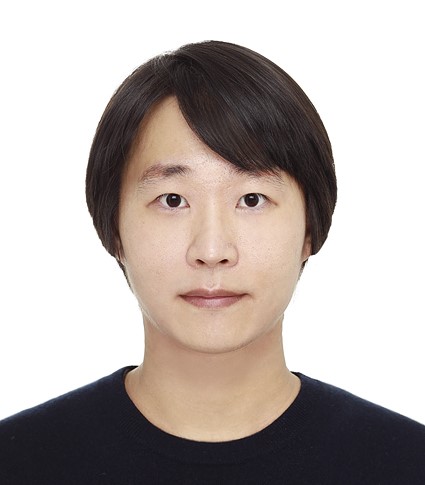}}]{Jeonghun Baek}
received the B.S. degree in Mechanical System Engineering from Tokyo University of Agriculture and Technology, Japan, in 2014, the M.S. degree in Informatics from Kyoto University, Japan, in 2016, and the Ph.D. degree in Information Science and Technology from The University of Tokyo, Japan, in 2023. After receiving his master’s degree, he worked in industry for four years as a research engineer, including positions at NCSOFT Corporation and NAVER Corporation. He is currently an Assistant Professor at the Mathematics and Informatics Center, Graduate School of Information Science and Technology, The University of Tokyo. His research interests include optical character recognition, large language models, and large multimodal models.
\end{IEEEbiography}

\vspace{-1mm}

\begin{IEEEbiography}[{\includegraphics[width=1in,height=1.25in,clip,keepaspectratio]{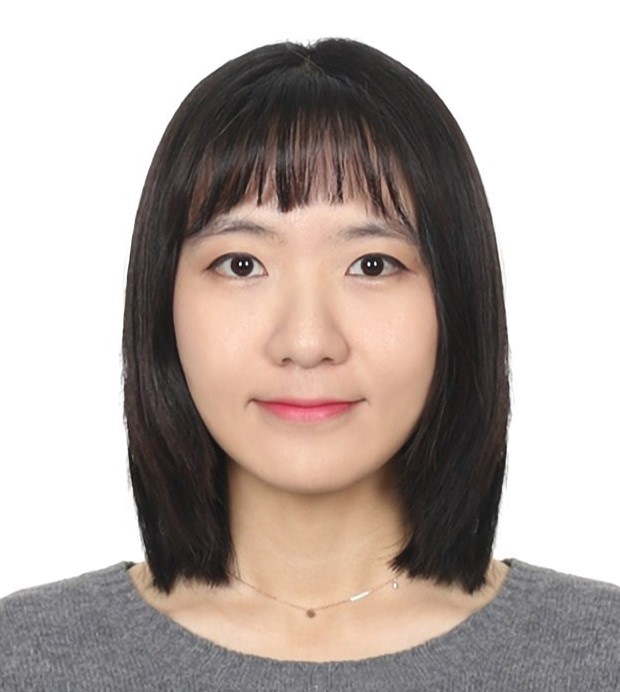}}]{Eunchung Noh}
received the B.A., M.A., and Ph.D. degrees in Spanish Linguistics from Seoul National University, Republic of Korea, in 2006, 2008, and 2018, respectively. She is currently a Principal Data and Machine Learning Engineer with the AI Core R\&D Group, AI Platform Team, Mobile eXperience (MX) Business at Samsung Electronics.
Her work centers on designing and deploying multilingual AI systems at scale, with a focus on data-centric AI, automated evaluation (LLM-as-a-Judge), and safety-aware modeling. She develops frameworks for multilingual data quality, trust, and evaluation, enabling robust and reliable AI across languages and cultural contexts. Her research interests include natural language processing, dialogue systems, and responsible AI.
\end{IEEEbiography}

\vspace{-1mm}

\begin{IEEEbiography}[{\includegraphics[width=1in,height=1.25in,clip,keepaspectratio]{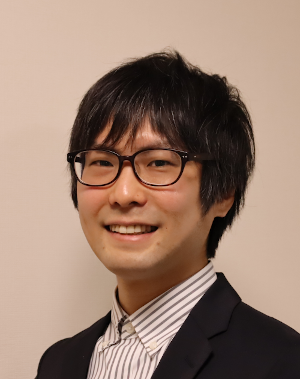}}]{Yusuke Matsui}
received the B.S., M.S., and Ph.D. degrees in information science and technology from The University of Tokyo, Japan, in 2011, 2013, and 2016, respectively. He is currently an Associate Professor with the Department of Information and Communication Engineering, Graduate School of Information Science and Technology, The University of Tokyo. His research interests include computer vision and data structure, with a particular interest in large-scale indexing.
\end{IEEEbiography}

\vspace{-1mm}

\begin{IEEEbiography}[{\includegraphics[width=1in,height=1.25in,clip,keepaspectratio]{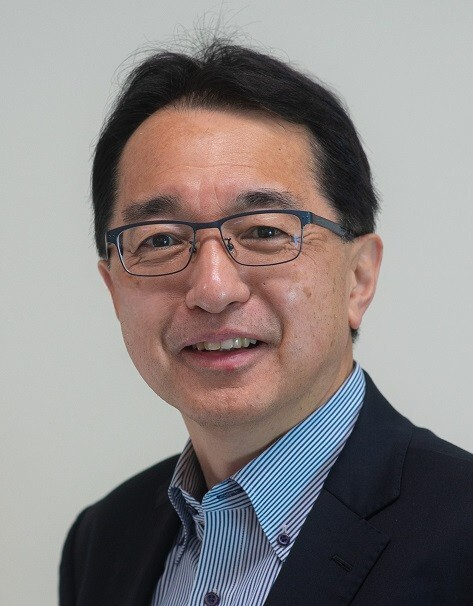}}]{Kiyoharu Aizawa} 
received his B.E., M.E., and Dr. Eng. degrees from the University of Tokyo in 1983, 1985, and 1988, respectively. He joined the faculty of the University of Tokyo in 1988 and was appointed Professor in 2001. From 1990 to 1992, he was a Visiting Assistant Professor at the University of Illinois- Urbana-Champaign. Following his retirement in March 2025, he was named Professor Emeritus of the University of Tokyo. He is currently a Project Professor at the Information Technology Center, the University of Tokyo, and a Professor at both Tokyo University of Science and Kyoto Tachibana University. His research spans a broad range of topics in image engineering and multimedia processing, to which he has made significant contributions. He has also contributed extensively to the academic community and having served as an Associate Editor of IEEE Transactions on Circuits and Systems for Video Technology, IEEE Transactions on Image Processing, IEEE Transactions on Multimedia, IEEE MultiMedia, and ACM Transactions on Multimedia Computing, Communications, and Applications, and as General Co-Chair of several major international conferences, including ACM Multimedia 2012 and ACM ICMR 2018. He is a recipient of the Medal of Honor with Purple Ribbon, the NHK Broadcasting Culture Award, and the Commendation for Science and Technology by MEXT. His other major honors include the IBM Japan Science Prize, Achievement Awards from IEICE and ITE, and several Best Paper Awards. He is a Fellow of IEEE, IEICE, and ITE. He is a member of Science Council of Japan.
\end{IEEEbiography}

\clearpage

\begin{figure*}[b]
    \centering
    \includegraphics[width=\linewidth]{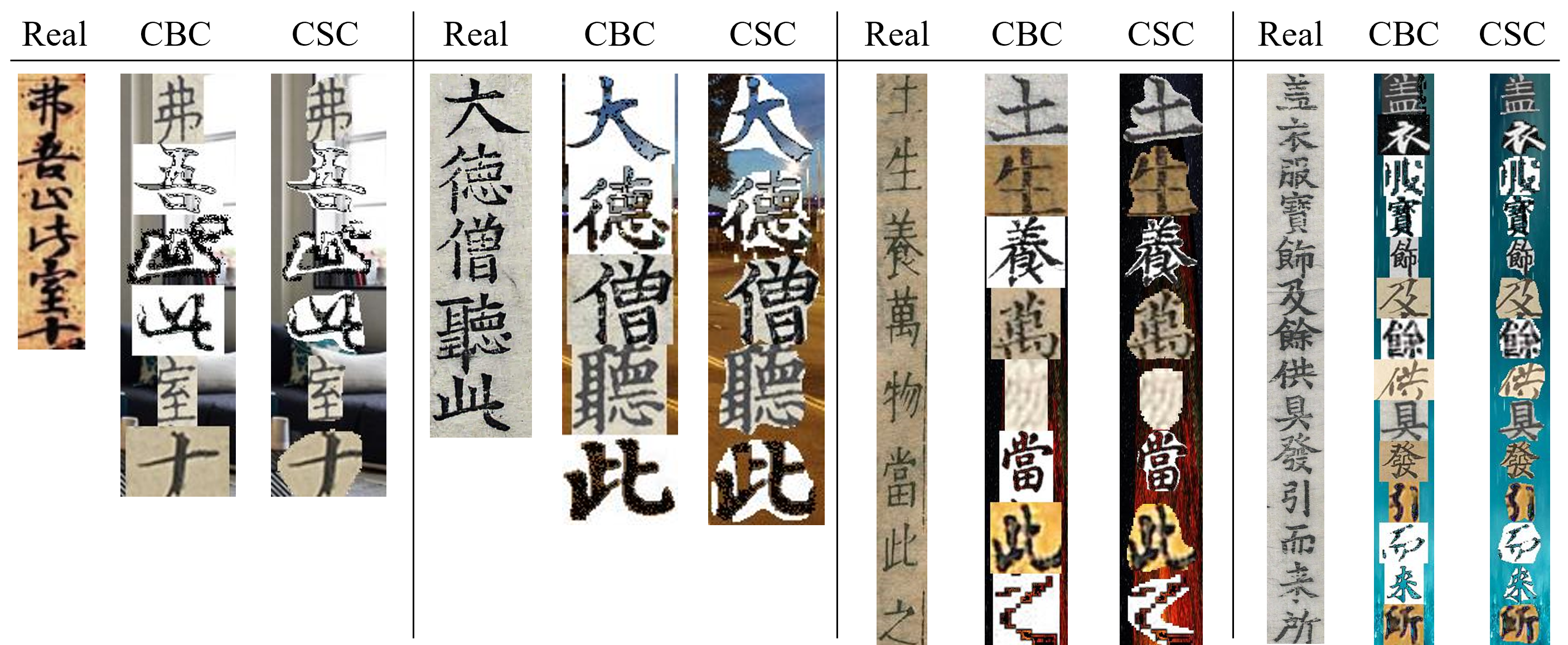}
    \vspace{-3mm}
    \caption{Examples of M5HisDoc~\cite{M5HisDoc} and combined images generated by CBC or CSC.}
    \label{sup-fig:data-M5HisDoc}
\end{figure*} 

\begin{figure*}[b] 
    \centering
    \includegraphics[width=\linewidth]{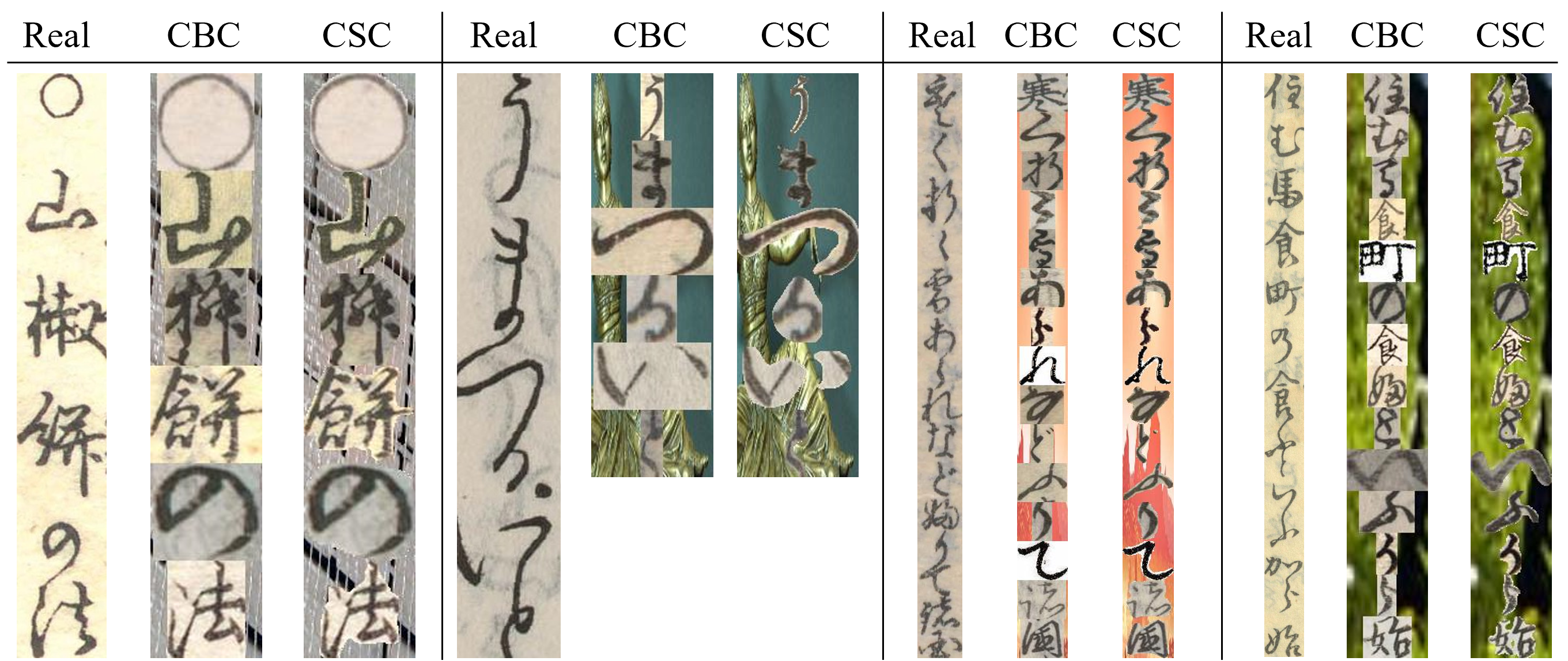}
    \vspace{-3mm}
    \caption{Examples of Kuzushiji~\cite{Kuzushiji} and combined images generated by CBC or CSC.}
    \label{sup-fig:data-Kuzushiji}
\end{figure*} 

\begin{figure*}[t] 
    \centering
    \includegraphics[width=\linewidth]{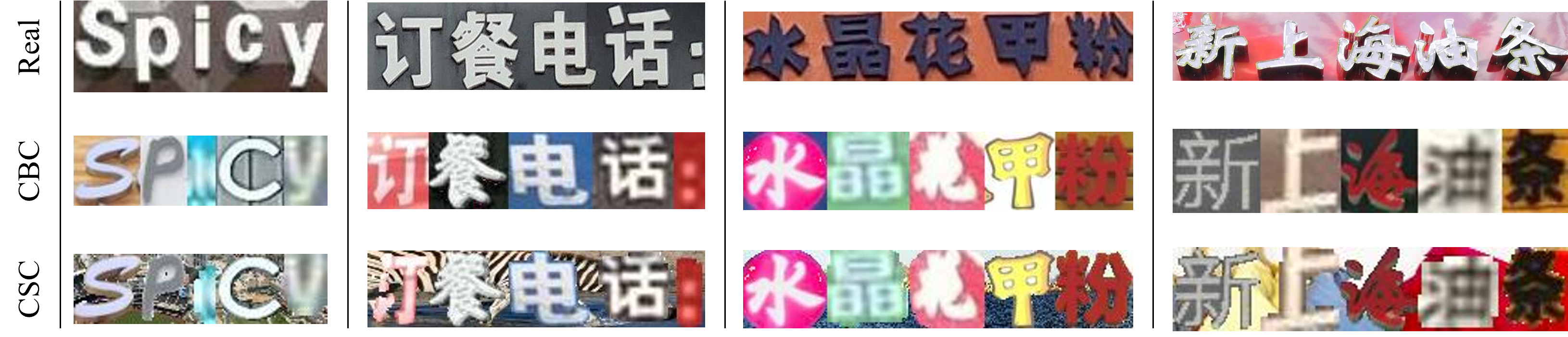}
    \vspace{-3mm}
    \caption{Examples of ReCTS~\cite{ReCTS} and combined images generated by CBC or CSC.}
    \label{sup-fig:data-ReCTS}
\end{figure*} 

\begin{figure*}[t] 
    \centering
    \includegraphics[width=\linewidth]{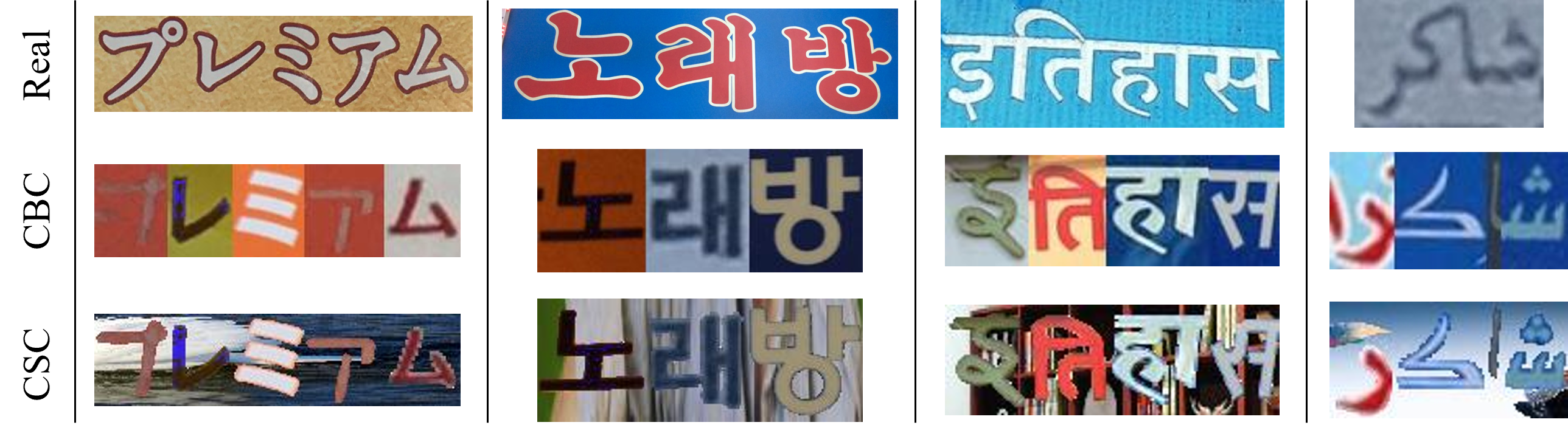}
    \vspace{-3mm}
    \caption{Examples of MLT19~\cite{MLT19} and combined images generated by CBC or CSC.}
    \label{sup-fig:data-MLT19}
\end{figure*} 


We provide detailed information about the low-resource text datasets and our experiments.

\subsection{More Examples of Each Dataset}\label{sup:examples}
Figures~\ref{sup-fig:data-M5HisDoc}, \ref{sup-fig:data-Kuzushiji}, \ref{sup-fig:data-ReCTS}, and \ref{sup-fig:data-MLT19} present additional examples from each dataset: M5HisDoc~\cite{M5HisDoc}, Kuzushiji~\cite{Kuzushiji}, ReCTS~\cite{ReCTS}, and MLT19~\cite{MLT19}.
Each figure shows real data alongside combined images generated by CBC or CSC. 
The samples from these datasets feature a variety of backgrounds.

\subsection{Preprocessing for Each Dataset}\label{sup:preprocessing}
\PARt{M5HisDoc}~\cite{M5HisDoc} is a Chinese historical document dataset that contains a variety of complex, multi-style data, including different layouts, document types, calligraphy styles, and backgrounds. 
M5HisDoc is divided into two subsets: M5HisDoc-R (regular) and M5HisDoc-H (hard). 
The hard version is more challenging data created by modifying the regular version.
For our experiments, we use only the regular version, which consists of real data. 
The dataset is already divided into training and test sets: 2,000 document images for training and 1,000 for testing. 
It includes line- and character-level annotations, which we use to collect line images and character boxes.
\IEEEpubidadjcol

\PARt{Kuzushiji}~\cite{Kuzushiji} is a Japanese historical document dataset. 
The text was written with a brush, resulting in a writing style that differs significantly from modern writing.
As shown in Fig.~\ref{sup-fig:data-Kuzushiji}, the boundaries between letters are sometimes unclear. 
Kuzushiji contains text images from 44 ancient Japanese literary works. 
The dataset is divided into training and test sets, which we use as is: 29 works for training and 15 for testing. 
While the dataset provides character-level annotations, it does not include line-level annotations. 
To create line-level images, we merge character boxes using the text line construction algorithm from CTPN~\cite{CTPN}.

\PARt{ReCTS}~\cite{ReCTS} consists of Chinese texts found on signboards. 
To attract customers walking along the street, the texts on these signboards are often written in unique fonts or arranged in creative layouts. 
ReCTS also includes some English texts. 
The dataset is divided into training and test sets, which we use as is: it contains 20K scene images for training and about 10K word images for testing. 
The dataset provides both word- and character-level annotations, which we use to collect word images and character boxes.

\PARt{MLT19}~\cite{MLT19} is a representative multi-lingual text (MLT) dataset introduced at the international conference on document analysis and recognition (ICDAR) 2019. 
MLT19 consists of texts in 10 languages: Arabic, Bengali, Chinese, English, French, German, Hindi, Italian, Japanese, and Korean. 
Each language has 1,000 scene images, with each image containing multiple words. 
Since the test set labels are not provided for MLT19, we split each language's training set into two parts: 900 images for training and 100 for testing. 
The dataset includes word-level annotations, which we used to collect word images. 
However, as MLT19 lacks character-level annotations, we manually annotated them. 
The details of the character annotation process are described in the following section \S\ref{sup:mlt}.

\subsection{Details of the Multilingual Text Dataset, MLT19}\label{sup:mlt}
MLT19~\cite{MLT19} consists of text images from various sources, such as street signs, advertisement boards, and photos from microblogs. 
As described in \S\ref{sup:preprocessing}, MLT19 includes text in 10 languages: Arabic (ARA), Bengali (BEN), Chinese (CHI), English, French, German, Hindi (HIN), Italian, Japanese (JPN), and Korean (KOR). 
Following the convention~\cite{MLT19}, the English, French, German, and Italian data are grouped together as Latin (LAT) data. 
Thus, while MLT19 contains text in 10 languages, it is categorized into 7 scripts, as is common practice~\cite{MLT19}. 
Table~\ref{sup-tab:MLT-data} presents the statistics for each script.

\begin{table}[h] 
\tabcolsep=0.11cm
    \caption{
        Statistics for each script in the MLT19 dataset.
        }
    \label{sup-tab:MLT-data}
    \centering
    \begin{tabular}{@{}l|rrrrrrr|r@{}}
        \toprule
        Count type & LAT & CHI & JPN & KOR & HIN & BEN & ARA & Total \\
        \midrule
        Train & 19K & 1,272 & 1,778 & 3,242 & 1,744 & 2,309 & 3,052 & 33K \\
        Test  & 4,153 & 156 & 288 & 481 & 268 & 278 & 369 & 5,993 \\
        Vocabulary & 4,719 & 1,097 & 1,250 & 2,414 & 830 & 1,076 & 1,725 & 13K \\
        Character & 55K & 5,527 & 11K & 12K & 7,274 & 5,298 & 12K & 107K \\
        Character types & 110 & 1,171 & 929 & 721 & 429 & 426 & 129 & 3,549 \\
        \bottomrule
    \end{tabular}
\end{table}

\PAR{Annotating Character Boxes}
We describe the process of annotating character boxes for each word image. 
First, we excluded illegible text from the MLT dataset, following the MLT19 paper~\cite{MLT19}, which states that ``some unintentional text may appear in some images. Such text -- usually very small, blurry, or occluded -- is marked to be ignored in the evaluation.''
Next, we manually annotated character boxes for each word image using axis-aligned bounding boxes, where each annotation includes the coordinates of the top-left and bottom-right points. 
To ensure annotation quality, three reviewers carefully reviewed the annotations after the initial annotation.

The intended use of creating character-level annotations of MLT19 is to facilitate and demonstrate the use of CBC and CSC.
These character-level annotations will be released on GitHub and licensed under the Creative Commons Attribution 4.0 International License (CC BY 4.0).

\begin{figure}[t]
    \vspace{-5mm}
    \centering
    \includegraphics[width=\linewidth]{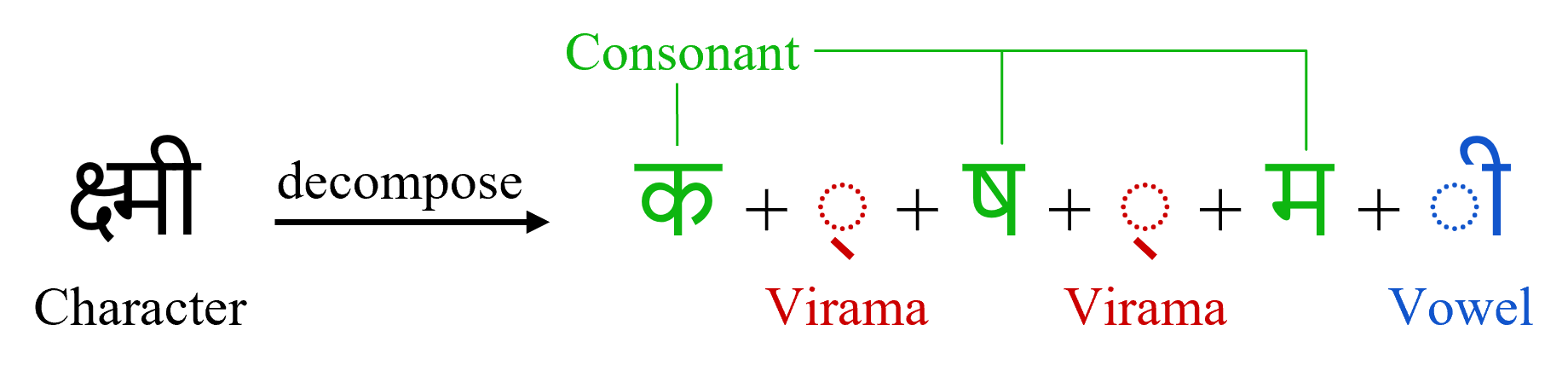}
    \caption{
    A HIN character {\dn \323wmF} can be decomposed into 6 sub-characters: 3 consonants, 2 viramas, and 1 vowel. 
    In our experiments, we use the combined character rather than the decomposed sub-characters.
    }
  \label{sup-fig:virama}
\end{figure}

\PAR{Character Types of HIN, BEN, and ARA}
In our experiments, the number of character types for HIN is 429. 
In contrast, a previous study~\cite{huang2021multiplexed} used only 110. 
This difference arises from the linguistic rule in HIN, where viramas and vowels are combined with consonants. 
Some HIN characters that contain a virama or vowel are decomposed into multiple sub-characters: consonant, virama, and vowel. 
Figure~\ref{sup-fig:virama} illustrates how one character, {\dn \323wmF}, is decomposed into six sub-characters: three consonants, two viramas, and one vowel. 
While the previous study~\cite{huang2021multiplexed} used decomposed sub-characters for HIN, we use the combined character because it visually matches the character in the word image. 
Similar to HIN, BEN and ARA follow the linguistic rule of combining sub-characters into a character, and we treat BEN and ARA the same way by using the combined character in our experiments.

\subsection{More about Each Dataset}
\PAR{License}
M5HisDoc is licensed under a Creative Commons Attribution-NonCommercial-NoDerivatives 4.0 International License (CC BY-NC-ND 4.0). 
Kuzushiji is licensed under a Creative Commons Attribution Share-Alike 4.0 International License (CC BY-SA). 
ReCTS does not have a specific license. 
MLT19 is licensed under a Creative Commons Attribution 4.0 License (CC BY 4.0).

\PAR{Release of the Data Used in Our Experiments}
We plan to release the data used in our experiments through platforms such as Dropbox or Huggingface. 
The data will be licensed under a Creative Commons Attribution 4.0 International License (CC BY 4.0). 
Since Kuzushiji, ReCTS, and MLT19 either permit redistribution or do not have a license, we plan to release the data as is.

M5HisDoc has a stricter license. 
Before using M5HisDoc, users must sign a legal commitment and obtain permission to use the dataset. 
According to this legal commitment, users are not allowed to distribute M5HisDoc without authorization. 
Therefore, we will seek permission from the authors of M5HisDoc to redistribute the data used in our experiments.
If we are unable to secure permission, we will release the preprocessing code instead of the dataset itself.

\PAR{Personally Identifiable Information or Offensive Content}
The datasets we used consist of text images and do not contain personally identifiable information or offensive content.


\subsection{Synthetic Data Generated by Competitors}
As described in \S V-B of the main text, we use STIGER~\cite{TIGER} and SMLT~\cite{SynthMLT} as competitors in our experiments. 
For STIGER, we generated synthetic data using the official STIGER code. 
We followed the default settings, with one exception: we did not randomly sample words from the word labels.

STIGER requires the following materials: word labels $W$ (vocabulary), fonts $F$, background textures $B$, and a color map $C$. 
A synthetic text image for a word $w$ from $W$ is generated through the following main steps:
(1) Sample a font from $F$ and render the characters of $w$ using the sampled font,
(2) Place each character of $w$ onto a straight or curved line to shape the word,
(3) Sample a color from $C$ or a background texture from $B$ and apply it to $w$,
(4) Apply text effects like borders, shadows, or extrusion to $w$,
(5) Apply perspective, skew, or rotation transformations to $w$,
(6) Sample a background texture from $B$ or create a simple background filled with a color sampled from $C$ and blend it with $w$,
(7) Apply visual noise such as Gaussian noise/blur, median blur, or JPEG compression artifacts.

For the fonts $F$, we use Google Fonts, as they are available under free licenses such as the Open Font License, Ubuntu Font License, and Apache License. 
For background textures, we use the same 8,000 background images as existing synthetic text generators~\cite{SynthText,SynthMLT}, which is also the setting used for CSC.

As for SMLT, it is a well-known synthetic multilingual text dataset. 
Bušta~\etal~\cite{SynthMLT} created SMLT using the widely-used synthetic text generator SynthText~\cite{SynthText}.
The samples in SMLT were generated using fonts. 
To ensure fair comparisons between the real data, CBSC, and SMLT, we unified as many elements as possible, including vocabulary and character types. 
We filtered the real data and SMLT to ensure they used the exact same vocabulary and character types. 
After filtering, we obtained 381K ground truth labels from SMLT. 
As described in \S V-B of the main text, we used these 381K ground truth labels to generate CBC and CSC.

\begin{table*}[ht] 
    \tabcolsep=0.12cm
    \caption{
    Comparison among CBSC, SMLT, and STIGER on MLT19.
    This table presents the results of MLT19 for each script. 
    CBSC outperforms SMLT and works well with both SMLT and STIGER. 
    C-SMLT consists of 127K CBC, 127K CSC, and 127K SMLT. 
    C-STIGER consists of 127K CBC, 127K CSC, and 127K STIGER.
    }
    \label{sup-tab:MLT}
    \centering
    \begin{adjustbox}{width=\textwidth}
    \begin{tabular}{@{}l|ccccccc|c|ccccccc|c|ccccccc|c@{}}
        \toprule
        & \multicolumn{8}{c|}{Model: CRNN~\cite{CRNN}} & \multicolumn{8}{c|}{Model: SVTR~\cite{SVTR}} & \multicolumn{8}{c}{Model: LISTER~\cite{LISTER}} \\ 
        Data & LAT & CHI & JPN & KOR & HIN & BEN & ARA & Avg. & LAT & CHI & JPN & KOR & HIN & BEN & ARA & Avg. & LAT & CHI & JPN & KOR & HIN & BEN & ARA & Avg. \\
        \midrule
        Real & 78.1 & 26.5 & 33.3 & 44.9 & 44.1 & 54.5 & 51.6 & 47.6 & 76.1 & 28.0 & 35.1 & 43.5 & 54.7 & 55.5 & 48.4 & 48.8 & 83.3 & 46.4 & 46.7 & 62.7 & 77.7 & 78.7 & 77.8 & 67.6 \\
        CBSC & 68.4 & 42.3 & 44.6 & 65.5 & 57.0 & 66.9 & 53.5 & 56.9 & 70.7 & 47.7 & 46.8 & 64.3 & 53.5 & 67.6 & 53.3 & 57.7 & 71.5 & 50.6 & 48.8 & 69.2 & 57.2 & 67.6 & 61.0 & 60.8\\
        SMLT & 63.8 & 45.2 & 42.2 & 61.0 & 40.4 & 42.4 & 71.7 & 52.4 & 66.9 & 45.4 & 46.4 & 63.4 & 43.2 & 43.8 & 76.0 & 55.0 & 65.4 & 50.7 & 46.9 & 67.3 & 44.8 & 47.4 & 79.9 & 57.5 \\
        STIGER & 70.7 & 46.6 & 42.6 & 64.2 & 62.2 & 71.8 & 71.6 & 61.4 & 72.4 & 54.7 & 49.0 & 67.3 & 66.9 & 73.9 & 77.0 & 65.9 & 71.9 & 57.5 & 51.0 & 68.4 & 68.2 & 73.7 & 75.4 & 66.6 \\
        C-SMLT & 67.3 & 50.8 & 46.4 & 67.6 & 58.0 & 71.1 & 75.0 & 62.3 & 69.8 & 52.3 & 47.3 & 66.1 & 60.0 & 71.9 & 77.9 & 63.6 & 71.0 & 57.3 & 52.0 & 72.1 & 62.0 & 70.1 & 81.8 & 66.6 \\
        \rowcolor{gray!15}
        C-STIGER & 74.8 & 52.7 & 46.3 & \textbf{70.5} & 66.2 & 76.8 & 74.3 & 65.9 & 76.2 & 56.0 & 51.6 & 69.4 & 67.2 & 75.2 & 79.4 & 67.9 & 76.0 & 59.7 & 51.6 & 72.5 & 66.7 & 75.4 & 82.3 & 69.2 \\  
        \midrule
        CBSC$\rightarrow$Real & 82.1 & 43.6 & 47.1 & 65.0 & 75.6 & 80.2 & 72.0 & 66.5 & 83.7 & 51.8 & 49.0 & 67.3 & 78.0 & 80.3 & 82.6 & 70.4 & 85.3 & 59.0 & 56.4 & 74.2 & 83.3 & 85.4 & 84.8 & 75.5 \\
        SMLT$\rightarrow$Real & 83.0 & 46.8 & 45.4 & 63.7 & 70.3 & 76.5 & 76.4 & 66.0 & 85.5 & 49.4 & 49.2 & 67.9 & 76.4 & 82.3 & 83.7 & 70.6 & 86.1 & 57.2 & 54.8 & 72.6 & 82.5 & 85.4 & 86.5 & 75.0 \\
        STIGER$\rightarrow$Real & 82.3 & 44.7 & 43.8 & 63.0 & 74.5 & 79.1 & 75.9 & 66.2 & 85.4 & 53.5 & 50.9 & 68.4 & \textbf{81.2} & 82.7 & 80.9 & 71.8 & 86.2 & 61.2 & 55.0 & 73.3 & 83.8 & 87.2 & 85.7 & 76.1 \\
        C-SMLT$\rightarrow$Real & \textbf{83.6} & 50.9 & 46.7 & 66.6 & 75.2 & \textbf{82.3} & 76.2 & 68.8 & \textbf{85.6} & 53.0 & 50.3 & 68.9 & 79.6 & 82.7 & 83.1 & 71.9 & \textbf{86.4} & 61.7 & \textbf{57.5} & \textbf{75.4} & 83.1 & 85.6 & \textbf{87.5} & \textbf{76.7} \\
        \rowcolor{gray!15}
        C-STIGER$\rightarrow$Real & 83.0 & 48.9 & 47.3 & 66.9 & \textbf{77.2} & 81.5 & 76.1 & 68.7 & 85.4 & 53.7 & 53.0 & 69.2 & 80.1 & \textbf{84.2} & 82.9 & 72.6 & 86.0 & \textbf{61.8} & 55.0 & 74.4 & \textbf{84.1} & \textbf{88.0} & 86.3 & 76.5 \\
        \midrule
        Real + CBSC & 82.4 & 52.4 & \textbf{51.2} & 69.6 & 75.2 & 80.1 & 73.4 & 69.2 & 83.9 & 56.3 & 52.6 & 67.4 & 77.1 & 80.7 & 80.3 & 71.2 & 83.2 & 59.4 & 54.4 & 72.1 & 79.1 & 81.5 & 81.4 & 73.0 \\
        Real + SMLT & 78.6 & 44.1 & 42.7 & 61.9 & 69.0 & 71.7 & 75.2 & 63.3 & 82.3 & 48.5 & 48.1 & 66.8 & 73.6 & 76.0 & 79.4 & 67.8 & 82.0 & 53.7 & 52.6 & 72.4 & 75.5 & 76.9 & 85.0 & 71.2 \\
        Real + STIGER & 81.1 & 50.9 & 48.3 & 66.6 & 72.4 & 81.1 & 77.3 & 68.2 & 83.3 & 54.2 & \textbf{53.2} & 69.4 & 78.2 & 83.1 & 81.8 & 71.9 & 83.0 & 59.5 & 55.5 & 73.6 & 82.3 & 83.9 & 81.7 & 74.2 \\
        Real + C-SMLT & 81.1 & 50.9 & 47.6 & 65.4 & 70.3 & 79.6 & \textbf{78.0} & 67.6 & 83.6 & 53.5 & 51.7 & 69.3 & 76.0 & 81.8 & 83.3 & 71.3 & 83.3 & 58.7 & 54.9 & 73.8 & 80.8 & 82.3 & 84.5 & 74.0 \\
        \rowcolor{gray!15}
        Real + C-STIGER & 82.3 & \textbf{54.5} & 47.6 & 68.5 & 74.0 & \textbf{82.3} & 77.2 & \textbf{69.5} & 84.2 & \textbf{57.4} & 52.2 & \textbf{71.4} & 79.5 & 81.2 & \textbf{84.1} & \textbf{72.9} & 83.3 & 61.0 & 57.1 & 75.1 & 79.7 & 83.5 & 84.5 & 74.9 \\
        \bottomrule
    \end{tabular}
    \end{adjustbox}
\end{table*}

\subsection{Results of MLT19 for Each Script}
Table~\ref{sup-tab:MLT} presents the results of MLT19 for each script, using real data, CBSC, SMLT, and STIGER. 
The results of MLT19, as discussed in the main text, are the averages across all scripts. 
When examining the results for each script, a similar trend is observed, consistent with the findings from Tables VII and VIII in the main text. 
The combination of CBSC and real data consistently improves performance compared to using real data alone. 
Additionally, CBSC outperforms SMLT and works well alongside both SMLT and STIGER.


\end{document}